\documentclass[letterpaper]{article}
\usepackage[preprint]{aaai2027}
\usepackage[hyphens]{url}
\usepackage{graphicx}
\usepackage{natbib}
\usepackage{caption}
\usepackage{booktabs}
\usepackage{array}
\usepackage{amsmath,amssymb,amsthm}
\usepackage{mathtools}
\usepackage{algorithm}
\usepackage{algpseudocode}
\usepackage{tikz}
\usetikzlibrary{arrows.meta,decorations.pathmorphing,positioning}

\newtheorem{theorem}{Theorem}
\newtheorem*{theorem*}{Theorem}
\newtheorem{lemma}{Lemma}
\newtheorem{proposition}{Proposition}
\newtheorem{corollary}{Corollary}
\newtheorem{definition}{Definition}

\theoremstyle{remark}

\newcommand{\OM}{\mathrm{OM}}
\newcommand{\MaskOM}{\operatorname{MaskOM}}

\newcommand{\dmax}{\Delta_{\max}}
\newcommand{\est}[1]{\hat{\Delta}_{#1}}
\newcommand{\whp}{w.h.p.}
\newcommand{\Mhard}{M_{\mathrm{hard}}}
\newcommand{\Msoft}{M_{\mathrm{soft}}}
\newcommand{\plock}{p_{\mathrm{lock}}}
\newcommand{\pesc}{p_{\mathrm{esc}}}

\newcommand{\Dl}{D_\ell}

\title{Fairness in Cooperative Coevolution: Ownership, Order, and Share}
\author{
    Shengchang Li\equalcontrib,
    Hao Dai\equalcontrib,
    Peilan Xu\corresponding
}
\affiliations{
    Nanjing University of Information Science and Technology, Nanjing, China\\
    is.lishch@gmail.com, daihaokiki@gmail.com, xpl@nuist.edu.cn
}

\begin{document}

\maketitle

\begin{abstract}
Many complex optimization problems decompose into coupled subproblems, and cooperative coevolution (CC) exploits this structure through decomposition and resource allocation. Contribution-based CC favors subproblems with high recent gains, although recent gain may underestimate delayed value that can disappear before it becomes observable. We use fairness in CC as an opportunity-protection principle with three dimensions: ownership, order, and share. On a constructed pseudo-Boolean family under blockwise single-bit local search with neutral acceptance, we show that self-ownership of a critical shared variable creates a scheduler-independent lock-in risk; topological victim-first sequencing protects acyclic cross-ownership under the stated defense and completion conditions; and, for the standard last-batch estimator and the broader score-dominance class analyzed, contribution-greedy scheduling requires \(2^{\Omega(n^{2/5})}\) evaluations, whereas a minimum-service scheduler reaches the optimum in \(\Theta(n\ln n)\) evaluations with high probability using an asymptotically vanishing protected share. Controlled experiments match the predicted mechanisms. On 186 public maximum-weight independent set instances, an order-aware portfolio scheduler improves the median objective by 1.14\% over full-budget contribution-greedy. A case study on a large language model (LLM)-based multi-agent system further shows that minimum-service protection improves held-out performance over recent-gain allocation.
\end{abstract}

\section{Introduction}
\label{sec:intro}

\begin{figure}[t]
\centering
\includegraphics[width=\columnwidth]{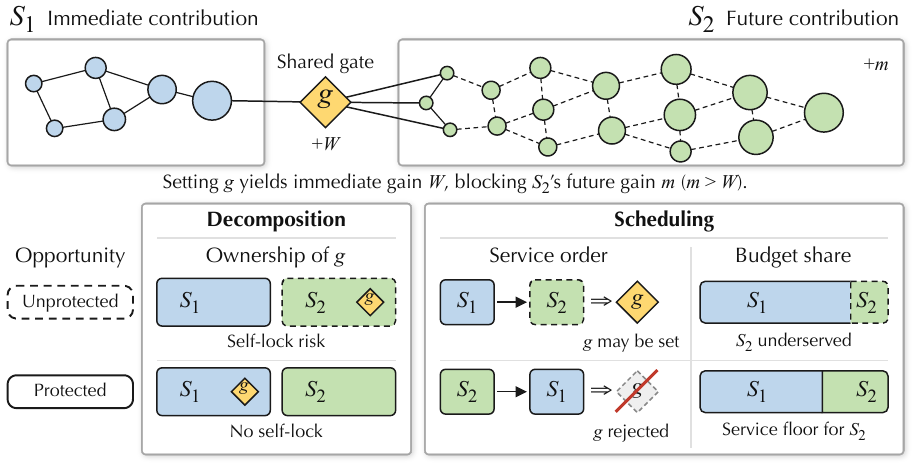}
\caption{Fairness in CC as protection of a future contribution opportunity, contrasting unprotected and protected choices across decomposition and scheduling: ownership (who controls $g$), order (who is served first), and share (how much timely service $S_2$ receives).}
\label{fig:intro}
\end{figure}

Many black-box optimization problems consist of interacting components. This structure appears in combinatorial optimization on community-structured graphs and in the automated design of multi-agent systems, where components can be optimized separately but must be evaluated jointly \citep{zhuge2024gptswarm,hu2025automated}. Cooperative coevolution (CC) exploits such structure through divide and conquer \citep{potter1994cooperative}. The divide step forms subproblems and, when variables are shared, determines which subproblem may update them \citep{omidvar2014cooperative,jia2022contribution}. The conquer step allocates evaluations across subproblems. Contribution-aware schedulers favor subproblems with larger recent gains \citep{omidvar2011smart,xu2023difficulty}, but recent gain need not reflect the improvement a subproblem can eventually realize.

This mismatch becomes critical when delayed value must be developed before another subproblem makes a conflicting decision. As Fig.~\ref{fig:intro} illustrates, committing to a shared decision can provide an immediate gain while preventing another subproblem from realizing a larger future improvement. If that subproblem is optimized early enough, the conflicting choice becomes unprofitable; otherwise its observable contribution may disappear and recovery may become exponentially difficult. Contribution-first allocation then reinforces the initial misassessment: low recent gain leads to little computation, insufficient computation prevents delayed value from appearing, and the missing gain justifies further neglect. On our constructed family, this failure requires a conflicting shared decision, a limited self-protection window, and a locked state that hides delayed contribution.

We view fairness in CC as efficiency-oriented protection of each subproblem's opportunity to realize its future contribution. A subproblem is protected when the decomposition preserves access to value-relevant decisions and the scheduler provides timely service for delayed value to emerge. This yields three dimensions: ownership determines who controls shared decisions, order determines whether affected subproblems are optimized before conflicting owners, and share determines whether they receive sufficient service. The corresponding interventions are decomposition changes, victim-first sequencing, and a minimum-service floor; the remaining budget may still follow observed contribution.

\paragraph{Contributions.} First, we introduce an opportunity-protection view of fairness in CC through ownership, order, and share. Second, on Masked OneMax under the blockwise local search, we establish one result per dimension: self-ownership creates a scheduler-independent lock-in risk; topological victim-first sequencing protects acyclic cross-ownership, whereas owner-first service incurs a constant gate-closure probability; and, for the analyzed estimator class, contribution-greedy requires \(2^{\Omega(n^{2/5})}\) evaluations, round robin requires \(\Theta(kn\ln n)\), and a scheduler satisfying the stated minimum-service floor achieves the asymptotically optimal \(\Theta(n\ln n)\) runtime with high probability. A deficit rule enforces this floor deterministically for any bounded score sequence. Third, controlled experiments validate the mechanisms; the order-aware portfolio improves the median objective by \(1.14\%\) on 186 public maximum-weight independent set (MWIS) instances, and minimum-service policies improve held-out performance in an LLM-based multi-agent system.

\section{Related Work}
\label{sec:position}

\paragraph{Adaptive allocation in cooperative coevolution.} Research on CC has largely focused on identifying variable interactions and allocating computation across the resulting subproblems \citep{omidvar2014cooperative,xu2021constraint,li2023dual}. Contribution-based schedulers prioritize subproblems by their observed objective gains, later enriched with difficulty and status information \citep{omidvar2011smart,xu2023difficulty,liu2025ensemble}. For overlapping problems, contribution has also been used to determine the assignment of shared variables \citep{jia2022contribution}. Closest to our motivation, \citet{zhang2025decomposability} identify the Matthew effect in CC allocation and mitigate it with normalized component fitness. Such methods improve the contribution signal or adjust the resulting shares, but do not distinguish whether a delayed contribution opportunity is lost through ownership, order, or persistent under-service. Rigorous runtime analysis exists for evolutionary algorithms on constructed pseudo-Boolean functions \citep{droste2002analysis} and for cooperative variants \citep{jansen2004cooperative}, but the effect of allocation and ownership policies on delayed-value subproblems remains largely unexplored.

\paragraph{Optimization of modular agentic systems.} Recent work increasingly treats agentic systems as modular optimization objects. Language-agent systems are optimized as computational graphs \citep{zhuge2024gptswarm}, through search over prompts, control flows, and their compositions \citep{hu2025automated}, or around functionality and collaboration structure \citep{li2026omac}. Components of such systems are evaluated jointly but improve at different rates, so distributing a limited optimization budget matters even with the workflow and operators fixed. Existing work mainly optimizes component content or collaboration structure; whether recent end-to-end gains systematically undervalue delayed-effect components has received little attention.

\paragraph{Fair online allocation.} The share dimension of our framework is related to deficit scheduling and fair online learning. Deficit-based queueing policies accumulate service shortfall to enforce explicit allocation guarantees \citep{shreedhar1995efficient,neely2010stochastic}. Bandit formulations similarly guarantee minimum pull rates \citep{patil2020achieving} or reward rates \citep{sinha2024banditq}, whereas upper-confidence-bound (UCB) bonuses encourage exploration without imposing an anytime minimum-service constraint \citep{auer2002finite}. Deficit compensation is particularly relevant to delayed-value subproblems because it provides a cumulative service guarantee rather than only an exploration incentive. Existing work, however, focuses on resource shares and does not address which subproblem controls a shared decision or whether an affected subproblem is optimized before that decision is made.

\section{Problem Formulation and Search Framework}
\label{sec:framework}

This section defines the pseudo-Boolean problem family, the blockwise cooperative coevolution process, and the search dynamics used in the analysis.

\subsection{The Masked OneMax Problem}
\label{sec:problem}

Let \(B_1,\ldots,B_k\) be disjoint sets of binary private variables, where \(|B_1|=L\) and \(|B_i|=\ell\) for \(i\geq2\). Let \(C=\{c_2,\ldots,c_k\}\) contain \(k-1\) binary shared variables, and let \(n=L+(k-1)(\ell+1)\). Here \(B_1\) is an unmasked block of \(L\) private bits yielding immediate gains, whereas \(B_2,\dots,B_k\) can each be masked by its shared variable in \(C\). For a variable set \(A\), let \(\OM(x_A)=\sum_{j\in A}x_j\) count its ones.

\begin{definition}[Masked OneMax]
\label{def:maskom}
For \(0<W<\ell\), the function \(\MaskOM_{k,\ell,L,W}:\{0,1\}^n\rightarrow\mathbb{R}\) is
\begin{equation}
\begin{split}
\MaskOM(x)={}&W\Big(\OM(x_{B_1})+\sum_{i=2}^{k}x_{c_i}\Big)\\
&+\sum_{i=2}^{k}(1-x_{c_i})\,\OM(x_{B_i}).
\end{split}
\label{eq:maskom}
\end{equation}
\end{definition}

When \(c_i=0\), the OneMax value of \(B_i\) contributes directly to the objective. When \(c_i=1\), this contribution is masked and replaced by the fixed reward \(W\). We assume \(4\mid\ell\) and set \(W=3\ell/4+1/2\); because \(W\) is non-integer, gate flips never have zero fitness change. Private variables are initialized independently and uniformly, while \(x_{c_i}=0\) for every \(i\geq2\). Since \(W<\ell\), the unique global optimum has all private variables equal to one and all shared variables equal to zero.

We refer to \(c_i\) as the gate associated with block \(B_i\): setting it can yield an immediate gain while masking the block's future value, thereby closing the opportunity illustrated in Fig.~\ref{fig:intro}. The objective remains fixed, but its CC decomposition may vary. An ownership assignment \(a:C\rightarrow\{1,\ldots,k\}\) specifies which subproblem may modify each gate, giving the optimizer blocks \(S_j(a)=B_j\cup\{c_i\in C:a(c_i)=j\}\). Because each gate has exactly one owner, \(S_1(a),\ldots,S_k(a)\) partition the decision variables. The analyses vary \(a\) while keeping Eq.~\eqref{eq:maskom} unchanged.

\subsection{Cooperative Coevolution with Blockwise Local Search}
\label{sec:algorithm}

We analyze a blockwise cooperative coevolution process that maintains one incumbent complete solution \(x\). Optimizing block \(i\) modifies only the variables in \(S_i(a)\), while all variables outside the block remain fixed and provide the collaborative context.

A scheduler \(\pi\) selects an active block \(i\) and a service length \(m\), possibly as a function of the complete search history. During each evaluation assigned to block \(i\), the local optimizer flips one uniformly selected bit in \(S_i(a)\), evaluates the resulting complete solution, and accepts it if its global objective value is no smaller than that of the incumbent. Thus, neutral moves are accepted. A service of length \(m\) repeats this update sequentially for \(m\) evaluations, so every mutation is applied to the most recently accepted incumbent.

\begin{algorithm}[ht!]
	\caption{Cooperative Coevolution with Blockwise Local Search}
	\label{alg:cc}
	\begin{algorithmic}[1]
		\Require Objective \(f\), ownership assignment \(a\), scheduler \(\pi\)
		\State Initialize \(x\), contribution records \(\est{i}\leftarrow0\), service counts \(r_i\leftarrow0\), history \(\mathcal{H}\leftarrow\emptyset\), and \(t\leftarrow1\)
		\State Evaluate \(F\leftarrow f(x)\)
		\Loop
		\State \((i,m)\leftarrow\pi(\mathcal{H}), \text{ where } m\geq 1\)
		\State \(F^{-}\leftarrow F\)
		\For{\(q=1,\ldots,m\)}
		\State Sample \(j\) uniformly from \(S_i(a)\)
		\State \(y\leftarrow x\); \(y_j\leftarrow1-x_j\)
		\State Evaluate \(F_y\leftarrow f(y)\)
		\State \(t\leftarrow t+1\); \(r_i\leftarrow r_i+1\)
		\If{\(F_y\geq F\)}
		\State \(x\leftarrow y\); \(F\leftarrow F_y\)
		\EndIf
		\EndFor
		\State \(\est{i}\leftarrow F-F^{-}\)
		\State Update \(\mathcal{H}\) with the service outcome
		\EndLoop
		\State \Return \(x\)
	\end{algorithmic}
\end{algorithm}

The contribution record \(\est{i}\) is the improvement in the incumbent objective obtained during the most recent service of block \(i\). A contribution-greedy scheduler selects an index in \(\operatorname*{arg\,max}_i\est{i}\); unless otherwise specified, its tie-breaking rule may be arbitrary. In the share analysis, all compared schedulers use a common service batch size \(b\), and each block first receives one probe batch. The ownership and order analyses allow the scheduler and service lengths to depend on the observed history.

Let \(r_i(t)\) denote the number of evaluations assigned to block \(i\) by evaluation time \(t\). Let \(y^{(t)}\) be the \(t\)-th complete solution evaluated, and define
\[
T=\min\{t\geq1:y^{(t)}=x^\star\}
\]
as the first evaluation at which the global optimum is sampled. Algorithm~\ref{alg:cc} is the search process analyzed throughout Sec.~\ref{sec:theory}.

\subsection{Preliminary Search Dynamics}
\label{sec:dynamics}

For \(i\geq2\), let \(v_i=\OM(x_{B_i})\) and \(\Dl=3\ell/4+1\). Flipping gate \(c_i\) changes the objective by
\begin{equation}
	\Delta f(c_i:0\to1)=W-v_i,\qquad \Delta f(c_i:1\to0)=v_i-W.
	\label{eq:gate-change}
\end{equation}
Because \(v_i\) is an integer and \(W=3\ell/4+1/2\), activating \(c_i\) is accepted exactly when \(v_i\leq3\ell/4\), whereas deactivating it is accepted exactly when \(v_i\geq\Dl\). We call gate \(c_i\) releasable when \(c_i=1\) and \(v_i\geq\Dl\), since a subsequent \(1\to0\) flip is then accepted.

We call block \(i\) \emph{protected} when \(c_i=0\) and \(v_i\geq \Dl\): in this state, activating its gate is permanently rejected. We call block \(i\) \emph{deeply locked} when \(c_i=1\) and \(v_i\leq5\ell/8\). These two states capture whether the future contribution of \(B_i\) has been preserved or suppressed.

\begin{lemma}[Basic search dynamics]
\label{lem:dynamics}
Under Algorithm~\ref{alg:cc}, the following hold for every \(i\geq2\).
\begin{enumerate}
\item If \(c_i=0\), a zero-to-one flip in \(B_i\) is accepted and a one-to-zero flip is rejected.
\item Once block \(i\) is protected, \(v_i\) is nondecreasing and \(c_i\) remains zero.
\item If \(c_i=1\), every flip in \(B_i\) is fitness-neutral and therefore accepted. Conditional on the flipped bit lying in \(B_i\),
\begin{equation}
\Pr(v_i\rightarrow v_i+1)=\frac{\ell-v_i}{\ell},\quad \Pr(v_i\rightarrow v_i-1)=\frac{v_i}{\ell}.
\label{eq:birth-death}
\end{equation}
\item There is an absolute constant \(c_{\mathrm{esc}}>0\) such that, from a deeply locked state, the probability that \(c_i\) becomes releasable within the next \(2^{c_{\mathrm{esc}}\ell}\) total evaluations is at most \(2^{-c_{\mathrm{esc}}\ell}\), under any subsequent scheduling policy.
\end{enumerate}
\end{lemma}

The first three statements follow directly from Eq.~\eqref{eq:gate-change}. For the last, the drift of the birth--death chain on \([5\ell/8,\,3\ell/4]\) is \((\ell-2v_i)/\ell\leq-1/4\), so reaching the release threshold requires crossing an interval of length \(\Omega(\ell)\) against constant negative drift \citep{oliveto2011simplified}.

The subsequent analysis studies whether each block becomes protected before its gate is activated.

\section{Theoretical Analysis}
\label{sec:theory}

All results concern Algorithm~\ref{alg:cc}. Complete proofs, explicit failure probabilities, and the compatibility of all parameter conditions are provided in Appendix~\ref{app:proofs}. The following initialization and defense bounds are used throughout.

\begin{lemma}[Initialization and timely protection]
\label{lem:init-protection}
Assume \(\ell\geq2048\ln n\), and define \(\varepsilon_{\mathrm{init}}=2kn^{-4}+2e^{-L/50}\). With probability at least \(1-\varepsilon_{\mathrm{init}}\), \(|v_i(0)-\ell/2|\leq\ell/32\) for every \(i\geq2\), and the number of zero-bits in \(B_1\) lies in \([0.4L,0.6L]\). If block \(i\) subsequently receives one probe batch of \(b\leq\ell/32\) evaluations while \(c_i=0\), then \(3\ell/8\leq v_i\leq5\ell/8\). Moreover, there is an absolute constant \(c_{\mathrm{def}}>0\) such that, whenever \(v_i\geq3\ell/8\) and \(c_i\) remains open, block \(i\) becomes protected within its next \(4|S_i(a)|\) own evaluations except with probability at most \(e^{-c_{\mathrm{def}}\ell}\).
\end{lemma}

The concentration claims are standard, and the protection bound follows by bounding the waiting time for at most \(3\ell/8+1\) accepted improvements along the OneMax gradient.

\subsection{Ownership: Scheduler-Independent Lock-In}
\label{sec:ownership}

Let \(\mathcal{I}_{\mathrm{self}}(a)=\{i:a(c_i)=i\}\) index the self-owned gates and \(\Mhard(a)=|\mathcal{I}_{\mathrm{self}}(a)|\) count them. For \(i\in\mathcal{I}_{\mathrm{self}}(a)\), let \(s_i=|S_i(a)|\), set \(m=\lfloor0.09\ell\rfloor\), and define \(p_i^{\mathrm{self}}=1-(1-1/s_i)^m\), the probability that block \(i\) proposes flipping its own gate within its first \(m\) evaluations.

\begin{theorem}[Ownership]
\label{thm:own}
For every ownership assignment \(a\) and every scheduler, including adaptive and history-dependent schedulers,
\begin{equation}
\Pr\!\big[T\leq2^{c_{\mathrm{esc}}\ell}\big]\leq\!\!\prod_{i\in\mathcal{I}_{\mathrm{self}}}\!\!\big(1-p_i^{\mathrm{self}}\big)+\Mhard(a)\,2^{-c_{\mathrm{esc}}\ell}+\varepsilon_{\mathrm{init}},
\label{eq:ownership-general}
\end{equation}
where \(c_{\mathrm{esc}}\) is the escape constant of Lemma~\ref{lem:dynamics}.
\end{theorem}

Conditioned on Lemma~\ref{lem:init-protection}, block \(i\) cannot become protected during its first \(m\) own evaluations, because \(v_i\) stays below \(5\ell/8\). Its self-owned gate is nevertheless proposed within those evaluations with probability \(p_i^{\mathrm{self}}\), and any such proposal is an immediate global improvement, so it is accepted and produces a deep lock: the block closes its own gate for short-term gain. This event depends only on block \(i\)'s local proposal sequence, so no interleaving of blocks can prevent it: a block cannot be scheduled against itself. Lemma~\ref{lem:dynamics} then bounds the probability of escaping any resulting lock.

\begin{corollary}[No scheduler-only repair]
\label{cor:self-ownership}
Suppose every self-owned block owns only its associated gate, so \(s_i=\ell+1\), and let \(c_\ell=1-\big(\tfrac{\ell}{\ell+1}\big)^{\lfloor0.09\ell\rfloor}\). Then
\begin{equation}
\Pr[T\leq2^{c_{\mathrm{esc}}\ell}]\leq(1-c_\ell)^{\Mhard(a)}+\Mhard(a)\,2^{-c_{\mathrm{esc}}\ell}+\varepsilon_{\mathrm{init}},
\label{eq:ownership-canonical}
\end{equation}
with \(c_\ell\geq0.077\) for \(\ell\geq110\). Hence if \(\Mhard(a)\geq1\), no scheduler achieves polynomial runtime with probability \(1-o(1)\), and the success probability decays geometrically in \(\Mhard(a)\).
\end{corollary}

On Masked OneMax, self-ownership is therefore a decomposition-level risk that scheduling alone cannot remove; avoiding this risk requires reassigning the gate.

\subsection{Order: Exposure and Acyclic Sequencing}
\label{sec:order}

Assume \(\Mhard(a)=0\). For each gate \(c_i\), call block \(i\) its \emph{victim} and block \(a(c_i)\) its \emph{owner}, and let \(H(a)\) be the victim--owner graph with edges \(i\to a(c_i)\). For each block \(u\) that must be protected, let \(m_u\) be an open-gate defense budget: with its gate open, block \(u\) fails to become protected within \(m_u\) own evaluations with probability at most \(\varepsilon_{d,u}\). Suppose also that, once all such blocks are protected, a completion schedule reaches the optimum within \(G\) evaluations except with probability \(\varepsilon_c\).

\begin{theorem}[Order]
\label{thm:order}
Let gate \(c_i\) be owned by block \(j\neq i\) with \(s_j=|S_j(a)|\).
\begin{enumerate}
\item If block \(j\) receives \(q\) evaluations while \(c_i=0\) and block \(i\) is not yet protected, then
\begin{equation}
\Pr\!\big(c_i\text{ activated in this window}\big)\geq1-\Big(1-\frac{1}{s_j}\Big)^q.
\label{eq:order-exposure}
\end{equation}
\item If \(H(a)\) is acyclic, serving each block \(u\) for \(m_u\) evaluations in any topological order of \(H(a)\), followed by the completion schedule, reaches the optimum within \(\sum_{u}m_u+G\) evaluations with failure probability at most \(\sum_{u}\varepsilon_{d,u}+\varepsilon_c\).
\end{enumerate}
\end{theorem}

Each evaluation of owner \(j\) proposes \(c_i\) with probability \(1/s_j\), and every such proposal is accepted while the victim is unprotected, giving part (1). For part (2), induction over the topological order shows that when block \(u\) is served, the victims of its gates are already protected, so its proposed closures are rejected, while its own gate's owner has not yet been served, so \(u\) defends with its gate open. The exposure in part (1) also shows that naively interleaving a share quota with victim-first sequencing can fail: service returned to an owner during the defense phase may close its victim's gate, as observed in Sec.~\ref{sec:exp-mwis}.

\begin{corollary}[Constant owner-first exposure]
\label{cor:order-exposure}
Under Theorem~\ref{thm:order}(1), if \(q\geq\alpha s_j\) for a constant \(\alpha>0\), the gate is activated before block \(i\) is protected with probability at least \(1-e^{-\alpha}\).
\end{corollary}

Victim-first ordering therefore matters when a small owner can accumulate \(\Omega(s_j)\) evaluations within its victim's defense window, whereas for a much larger owner a minimum-service floor alone suffices.

\subsection{Share: A Three-Way Runtime Separation}
\label{sec:share}

For the share analysis, we consider the assignment \(a(c_i)=1\) for all \(i\), so \(S_1(a)=B_1\cup C\) and \(S_i(a)=B_i\) for \(i\geq 2\). This assignment isolates the scheduling race between the large gate-owning block and the small delayed-value blocks. All schedulers begin with one probe batch of \(b\) evaluations per block. Contribution-greedy then selects a block with maximum last-batch contribution, whereas round robin serves the blocks cyclically.

For service quotas \(\rho = (\rho_1,\dots,\rho_k) \in [0,1]^k\) and an allowed lag \(\delta \geq 0\), a scheduler satisfies a \((\rho,\delta)\) \emph{minimum-service floor} if
\begin{equation}
r_i(t)\geq\rho_i t-\delta
\label{eq:minimum-service}
\end{equation}
for every block \(i\) and every round boundary \(t\). The following deficit rule enforces such a floor for any bounded score sequence:

\begin{lemma}[Deficit rule: a deterministic floor]
\label{lem:antistarv}
Fix quotas \(\rho\) with \(\sum_i\rho_i\leq1\), a weight \(\lambda>0\), and any a priori bound \(\dmax\) on a single batch gain. The deficit rule serves \(\operatorname*{arg\,max}_i\,[\est{i}+\lambda D_i(t)]\), where \(D_i(t)=\max\{0,\rho_i t-r_i(t)\}\) is block \(i\)'s service deficit. For every sequence of contribution estimates \(\est{i}(t)\in[0,\dmax]\), arbitrary and even adversarial, it satisfies Eq.~\eqref{eq:minimum-service} with
\begin{equation}
\delta(\lambda)=k\Big(\frac{\dmax}{\lambda}+b\Big)+b.
\label{eq:delta-lambda}
\end{equation}
\end{lemma}

The proof is a potential-function induction on \(\sum_j D_j\). The guarantee follows from the bounded score and deficit term, so score quality affects efficiency but not the service bound. The score \(\est{i}\) may therefore represent any bounded signal, such as the persistent-contribution score used in Sec.~\ref{sec:exp-llm}. On Masked OneMax, \(\lambda\geq4kbW/\ell\) gives \(\delta(\lambda)\leq\ell/2\).

The runtime statements use the representative scaling
\begin{equation}
k=\Theta(n^{1/10}),\quad b=\Theta(n^{1/5}),\quad \ell=\Theta(n^{2/5}),
\label{eq:scaling}
\end{equation}
with \(L=n-(k-1)(\ell+1)\), together with \(4\mid\ell\), \(\ell\geq2048\ln n\), \(\ln^2n\leq b\), \(32kb\leq\ell\), and \((k-1)(\ell+1)\leq n/2\).

\begin{lemma}[Contribution-greedy lock-in]
\label{lem:greedy-lock}
Let \(\tau_{\mathrm{leave}}\) be the first post-probe round in which contribution-greedy does not serve block 1, and \(\tau_{\mathrm{lock}}(i)\) denote the first evaluation at which block \(i\) becomes deeply locked. Under the standard last-batch contribution estimate, or any estimator that scores every unserved small block strictly below every nonempty block-1 batch during the starvation phase,
\begin{equation}
\Pr\!\big(\exists i\geq2:\ \tau_{\mathrm{lock}}(i)<\tau_{\mathrm{leave}}\big)\geq1-\varepsilon_{\mathrm{greedy}},
\label{eq:greedy-lock-event}
\end{equation}
where \(\varepsilon_{\mathrm{greedy}}=O(\varepsilon_{\mathrm{init}}+n^{-1}+ke^{-c_gb}+\ln n/b)\) for an absolute constant \(c_g>0\); under Eq.~\eqref{eq:scaling}, \(\varepsilon_{\mathrm{greedy}}=O(n^{-1/5}\ln n)\).
\end{lemma}

After probing, Lemma~\ref{lem:init-protection} keeps every small block below \(5\ell/8\), so its recorded contribution is at most \(b\), whereas each nonempty batch of block 1 gains at least \(\ell/8>b\): block 1 is selected under strict score dominance, and no tie ever arises. Block 1's local search consumes its improving positions, including the gates, in uniform random order, so with high probability some gate is activated, leaving its block deeply locked, before greedy first leaves block 1.

\begin{lemma}[Timely protection; universal lower bound]
\label{lem:timely-protection}
(i) Under round robin, some gate is activated before its block is protected with probability \(O(\varepsilon_{\mathrm{init}}+k\ell/n+ke^{-c_{\mathrm{def}}\ell})\); under any scheduler satisfying Eq.~\eqref{eq:minimum-service} with \(\rho_i\geq\kappa/(k-1)\) for \(i\geq2\) (aggregate small-block quota \(\kappa\)) and \(\delta\leq\ell/2\), the probability is \(O(\varepsilon_{\mathrm{init}}+k^2\ell/(\kappa n)+ke^{-c_{\mathrm{def}}\ell})\).
(ii) For every scheduler, \(T\geq(1-o(1))\,|S_1(a)|\ln L\) with high probability.
\end{lemma}

Part (ii) is a coupon-collector bound: with high probability \(B_1\) initially contains \(\Theta(L)\) zero-bits, and every such position must be selected by the local search before the optimum can be sampled, independently of scheduling.

\begin{theorem}[Share: three-way separation]
\label{thm:share}
Under the preceding conditions:
\begin{enumerate}
\item Contribution-greedy with any tie-breaking rule satisfies
\(\Pr(T_{\mathrm{greedy}}\leq2^{c_{\mathrm{esc}}\ell})\leq\varepsilon_{\mathrm{greedy}}+k2^{-c_{\mathrm{esc}}\ell}\) and
\begin{equation}
\mathbb{E}[T_{\mathrm{greedy}}]\geq(1-o(1))\,2^{c_{\mathrm{esc}}\ell}=2^{\Omega(n^{2/5})}.
\label{eq:greedy-runtime-expectation}
\end{equation}
\item Round robin satisfies \(T_{\mathrm{rr}}=\Theta(k\,n\ln n)\) with probability \(1-O(n^{-1/2})\).
\item Any scheduler satisfying Eq.~\eqref{eq:minimum-service} with
\begin{equation}
\rho_1\geq\frac{1}{2},\quad \rho_i\geq\frac{\kappa}{k-1}\ (i\geq2),\quad \delta\leq\frac{\ell}{2},
\label{eq:floor-conditions}
\end{equation}
and \(\kappa^\star\leq\kappa\leq1/4\), where \(\kappa^\star=5k^2\ell\ln n/L\), satisfies \(T_{\mathrm{floor}}=\Theta(n\ln n)\) with probability \(1-O(k^2\ell/(\kappa n)+n^{-1})\), which is asymptotically optimal by Lemma~\ref{lem:timely-protection}(ii).
\end{enumerate}
\end{theorem}

Part (1) combines Lemma~\ref{lem:greedy-lock} with the escape bound of Lemma~\ref{lem:dynamics}. For part (2), Lemma~\ref{lem:timely-protection}(i) first protects all gates, but round robin gives block \(1\) only a \(1/k\) service share, inflating its \(\Theta(n\ln n)\) coupon cost to \(\Theta(kn\ln n)\) total evaluations. For part (3), the floor delivers each small block's defense budget in time, while \(\rho_1\geq1/2\) lets block 1 complete within \(\Theta(n\ln n)\).

\begin{corollary}[Vanishing protected share]
\label{cor:vanishing-share}
Under Eq.~\eqref{eq:scaling}, Theorem~\ref{thm:share} permits the sufficient choice \(\kappa=\kappa^\star=\Theta(n^{-2/5}\ln n)=o(1)\). Thus, under the theorem’s conditions, an asymptotically vanishing aggregate protected share is sufficient to avoid the exponential runtime of Theorem~\ref{thm:share}(1) while retaining the high-probability \(\Theta(n\ln n)\) runtime of Theorem~\ref{thm:share}(3).
\end{corollary}

The preceding upper bounds are high-probability statements for plain runs. Polynomial expected runtime for the floor and round-robin strategies follows for the analyzed restart variants, whereas contribution-greedy remains exponential under any restart period.

\section{Experiments}
\label{sec:experiments}

We first validate all three mechanisms on Masked OneMax. We then study order in community-structured MWIS problems and share in a reversible large language model (LLM)-based multi-agent workflow. Paired runs use identical initialization, variation, acceptance, and fixed evaluation budgets, differing only in ownership or scheduling. Protocols and analysis criteria were specified before execution; instance constructions, full protocols, figures, and statistics are in Appendices~\ref{app:benchmarks} and~\ref{app:details}.

\subsection{Validation on Masked OneMax}
\label{sec:exp-sc}

All three predicted mechanisms appear at finite scale as stated. The experiments use Algorithm~\ref{alg:cc} with the main setting \(k=4\), \(\ell=40\), \(b=8\), \(W=3\ell/4+1/2\), \(\kappa=0.25\), and \(L=5000\), with at least 30 paired runs per configuration, and compare contribution-greedy, round robin, and the deficit rule of Lemma~\ref{lem:antistarv} (\emph{balanced}).

\paragraph{Share.}
The measurements agree quantitatively with the separation predicted by Theorem~3. The measured log--log slopes are \(1.105\) for round robin and \(1.121\) for balanced, consistent with \(\Theta(kn\ln n)\) and \(\Theta(n\ln n)\). Across 18 \((k,\kappa)\) cells, the paired balanced-over-round-robin speedup matches the predicted service-share ratio \(k(1-\kappa)\) with median error \(4.6\%\). The exponential factor is measured through the conditional escape time, whose semi-log fit has slope \(0.578\) and coefficient of determination \(R^2=0.9998\), close to the drift-based exponent of about \(0.55\). With per-strategy restart periods, round robin and balanced complete \(30/30\) runs each while strict contribution-greedy completes \(0/30\), and the paired-seed runtime ratio at \(k=8\) is \(5.99\) against the predicted \(6\). No run violates the deterministic floor bound of Lemma~\ref{lem:antistarv}, and steady-state shares match predictions. A UCB-style exploration bonus does not provide comparable protection: it leaves a block unserved for up to 98 batches, whereas the deficit rule's longest starvation period is 31 batches and remains within its deterministic bound.

\paragraph{Ownership.}
Varying \(\Mhard(a)\) tests Corollary~\ref{cor:self-ownership}: success probability decays geometrically in the number of self-owned gates (\(R^2=0.908\) at \(\ell{=}40\)), and the decay steepens at \(\ell=80\). The closure outcome is identical across all four schedulers in the 194 comparable early-window histories.

\paragraph{Order.} Under the acyclic cross-ownership setting, victim-first sequencing protects every affected block before its owner is served, yielding 30/30 successes and zero gate closures at both \(k=4\) and \(k=8\). The owner-first exposure predicted by Theorem~\ref{thm:order}(1) is tested on the planted family below. Switch-off experiments show that each ingredient is necessary for the observed failure on this construction; restoring contribution visibility alone raises greedy success from \(56.7\%\) to \(100\%\).

\subsection{Application to Community-Structured MWIS}
\label{sec:exp-mwis}

MWIS realizes an expiring contribution opportunity through feasibility rather than an engineered masking term. Communities define the CC blocks; a boundary \emph{gate vertex} of weight \(W\), adjacent to \(m\) mutually compatible vertices of another community with \(2<W<m\), yields an immediate gain when selected but excludes that community's larger aggregate value, so selecting it is the analog of activating \(c_i\) in Eq.~\eqref{eq:maskom}. On planted community-structured instances, we fix the decomposition, local search, and evaluation budget and compare contribution-greedy, round robin, balanced, and a victim-first portfolio scheduler, which ranks blocks by a short solo probe, serves them in that order, and reserves part of the budget for a contribution-greedy shadow, returning the served track only when it exceeds the shadow by a pre-specified margin.

\begin{table}[t]
\centering
\small
\setlength{\tabcolsep}{7pt}
\begin{tabular}{@{}lcc@{}}
\toprule
Policy & Median objective & Closed gates \\
\midrule
contribution-greedy & \(102.5\) & \(7\) \\
round robin & \(125.0\) & \(4\) \\
balanced & \(147.5\) & \(1\) \\
victim-first & \(\mathbf{155.0}\) & \(\mathbf{0}\) \\
\bottomrule
\end{tabular}
\caption{Planted MWIS: medians over 5 isomorphic instances \(\times\) 10 paired seeds, identical pipeline in every row. Every median equals \(155-7.5\times(\text{closed gates})\).}
\label{tab:mwis}
\end{table}

\begin{figure}[t]
\centering
\includegraphics[width=\columnwidth]{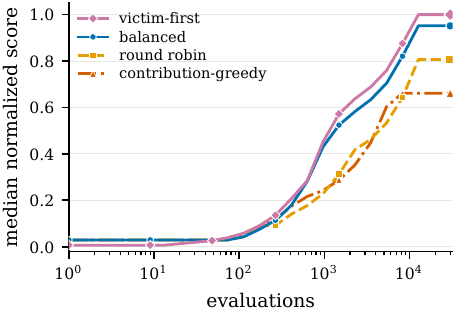}
\caption{Anytime performance on planted MWIS: median score over 30 paired seeds, normalized by the paired best final, with interquartile bands.}
\label{fig:mwis}
\end{figure}

Table~\ref{tab:mwis} and Fig.~\ref{fig:mwis} reproduce the predicted reversal between short-term and final performance: contribution-greedy takes the immediately profitable gate vertices and eventually closes all seven gates, as do cumulative-contribution baselines CBCC1 and CBCC2 \cite{omidvar2011smart}, while victim-first sequencing postpones those gains, permanently overtakes it after \(173\) evaluations (\(0.6\%\) of the budget), and reaches the optimum in \(50/50\) controlled end-to-end runs. Assigning each gate to its own community drops both balanced and victim-first from 155 to 102.5, confirming that scheduling cannot repair this decomposition error (Theorem~\ref{thm:own}). Interleaving the same victim-first order with a parallel share quota closes exactly one gate, illustrating the owner-service exposure in Theorem~\ref{thm:order}(1). On a slow-clock variant where grabs are rare, greedy still fails (median \(84.5\)) while balanced and victim-first reach \(155\) in \(30/30\) runs. This variant isolates persistent under-service as the failure cause and the service floor as the corresponding remedy.

\begin{figure}[t]
\centering
\includegraphics[width=\columnwidth]{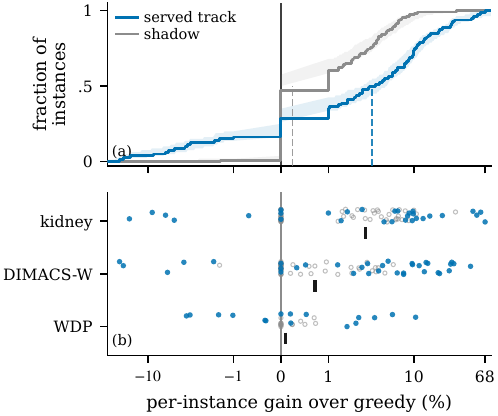}
\caption{Per-instance gain over full-budget contribution-greedy on 186 public instances. (a) Empirical cumulative distribution functions grouped by the scheduler's output rule. (b) Results by family (WDP: CATS winner determination); filled markers indicate served-track selection. Axes are symmetric-log and linear inside \(\pm1\%\).}
\label{fig:public-profile}
\end{figure}

We then fix the decomposition, local search, and 30,000-evaluation budget and compare scheduling on 186 public conflict-graph instances: Combinatorial Auction Test Suite (CATS) winner-determination graphs (30) \citep{leytonbrown2000cats}, kidney-exchange graphs (79) \citep{dickerson2012optimizing}, and second DIMACS challenge clique graphs \citep{johnson1996cliques} under the standard \(w_i=(i\bmod200)+1\) weighting (DIMACS-W, 77); the last two use the maximum-weight-clique conversion of \citet{mccreesh2017maximum}. For each instance, we average the 10 paired runs before computing the instance-level difference. Across all instances, the victim-first scheduler improves the median objective by \(1.14\%\) over full-budget contribution-greedy (Table~\ref{tab:public}, Fig.~\ref{fig:public-profile}). Its output rule selects the served track on 80 instances, where the median gain is \(3.22\%\) and remains \(2.92\%\) against equal-budget multi-start greedy; the shadow-selected remainder is near-neutral. Because this split is output-dependent, the all-instance result is primary. All 186 Louvain decompositions \citep{blondel2008fast} have \(M_{\mathrm{hard}}=0\). In a post-hoc split by small-owner exposure (\(M_{\mathrm{soft}}>0\)), the median gain over equal-budget multi-start is \(+1.84\%\) on the 37 exposed instances and \(0.00\%\) on the other 149 (\(+1.88\%\) vs.\ \(+0.70\%\) over greedy).

\begin{table}[ht!]
\centering
\small
\begin{tabular}{@{}lccc@{}}
\toprule
Output & \(N\) & gain vs.\ greedy & better/tie/worse \\
\midrule
served track selected & \(80\) & \(+3.22\%\) & \(57/7/16\) \\
shadow selected & \(106\) & \(+0.25\%\) & \(56/47/3\) \\
all instances & \(186\) & \(+1.14\%\) & \(113/54/19\) \\
\bottomrule
\end{tabular}
\caption{Public campaign: median relative objective change against full-budget contribution-greedy. The first two rows stratify instances by the scheduler's output rule; the all-instance row is the primary result.}
\label{tab:public}
\end{table}

\subsection{Application to LLM Multi-Agent Optimization}
\label{sec:exp-llm}

In automated optimization of LLM-based multi-agent systems, budget allocation across agents is typically out of scope or handled by regret-style exploration without per-agent minimum-share guarantees \citep{li2026omac,hong2026maspob}. This experiment holds the optimizer fixed and varies only the allocation to evaluate the share dimension in a real black-box system: workflow edits are reversible, so no gate closes, and the risk is chronic under-service of roles with delayed gains. The system is a five-role question-answering workflow (Planner, Selector, Reasoner, Verifier, Synthesizer) on HotpotQA distractor questions \citep{yang2018hotpotqa}. Each role's workflow is one CC block, executed end-to-end by a local Qwen3.5-4B model. A stronger model generates workflow edits; it does not execute the question-answering workflow. All arms start from identical minimal initial workflows, share a common probe (5 of 30 generations), and differ only in how the remaining 25 generations of candidate evaluations are allocated: contribution-greedy, round robin, or balanced. The 500-question held-out set is evaluated only after all arms complete optimization.

The balanced arm enforces the minimum-service floor of Lemma~\ref{lem:antistarv} with \(\rho_i = 0.1\): whenever a role falls below its quota, underserved roles are served first, and the residual budget follows a bounded persistent-contribution score combining candidate hit rate and cross-window gain retention. Thus, every role maintains its minimum-service guarantee while residual allocation remains contribution-driven.

\begin{table}[ht!]
\centering
\scriptsize
\setlength{\tabcolsep}{3pt}
\begin{tabular}{@{}lccc@{}}
\toprule
Policy & F1 & Selector recall & EM \\
\midrule
contribution-greedy & \(0.657\pm0.064\) & \(0.863\pm0.065\) & \(0.515\pm0.051\) \\
round robin & \(0.689\pm0.085\) & \(0.891\pm0.070\) & \(\mathbf{0.543}\pm0.077\) \\
balanced & \(\mathbf{0.693}\pm0.031\) & \(\mathbf{0.908}\pm0.040\) & \(0.539\pm0.018\) \\
\bottomrule
\end{tabular}
\caption{Held-out HotpotQA performance on 500 questions, reported as mean \(\pm\) standard deviation over three paired runs. All arms use the same optimizer, candidate budget, and acceptance rules. Answer F1 and exact match (EM) evaluate final answers, and selector recall evaluates intermediate retrieval.}
\label{tab:llm}
\end{table}

Contribution-greedy has the lowest observed value on all three metrics (Table~\ref{tab:llm}), whereas both policies that guarantee service to every role improve all three. Even in a reversible workflow, recent-gain allocation drops coupled roles below the minimum-service floor during optimization, degrading both intermediate retrieval and final answers. Round robin satisfies this floor and recovers most of the gain, confirming the value of minimum-service protection, yet lacks contribution-guided focus and spreads evaluations evenly regardless of progress. Pairing the floor with persistent-contribution scoring lets balanced maintain per-role service guarantees while concentrating residual updates on productive roles, yielding the highest F1 and selector recall and the smallest standard deviations on all three metrics, while round robin has slightly higher EM.

\section{Conclusion}
\label{sec:conclusion}

Fairness in cooperative coevolution is not equal division, but protection of each subproblem's opportunity to reveal delayed contribution. On Masked OneMax, ownership, order, and share reveal three distinct failure channels: self-ownership creates a scheduler-independent lock-in risk, victim-first sequencing protects acyclic cross-ownership, and a minimum-service floor avoids the exponential failure of contribution-greedy while retaining asymptotically optimal high-probability runtime with an asymptotically vanishing aggregate protected share. Controlled experiments validate these mechanisms. The MWIS study demonstrates the value of order-aware scheduling on public instances, while the LLM case study supports minimum-service protection over unconstrained recent-gain allocation. These interventions address different causes of opportunity loss and are not interchangeable. When multiple failure channels coexist, the interventions apply sequentially rather than by interleaving, resolving self-ownership in decomposition before completing victim-first defense against small cross-owners and then enforcing the service floor. Identifying the active dimension from black-box observations and handling cyclic ownership remain open. Overall, short-term contribution can suppress larger future value, so CC should protect such opportunities through the appropriate decomposition or scheduling intervention.

\section*{Acknowledgments}
This work was supported by the National Natural Science Foundation of China under Grant 62602284.

\bibliography{faircc}

\clearpage
\appendix

\section{Proofs}
\label{app:proofs}

This part proves every result of the main text and states the auxiliary
results the experiments rely on. The correspondence is: main-text
Lemma~\ref{lem:dynamics} packages L1 and L4 below; Lemma~\ref{lem:init-protection}
packages L2 and L3 (the \(\ell/32\) radius follows from (P2));
Lemma~\ref{lem:greedy-lock} packages L5 and L6; Lemma~\ref{lem:timely-protection}
packages L7, L8, and Proposition~U.
Throughout, the three compared schedulers are contribution-greedy, round robin,
and balanced, the deficit rule of Lemma~\ref{lem:antistarv}.

\subsection{Notation, Probability Space, and Stopping Times}
\label{app:notation}

\paragraph{Asymptotics and \whp{}}
$O/\Omega/\Theta$ refer to $n\to\infty$; subscripted constants are absolute and fixed at first use. ``With high probability'' (\whp{}) means probability $1-o(1)$; failure rates are stated explicitly wherever they enter a runtime bound (e.g.\ $O(n^{-1/5}\ln n)$).

\paragraph{Probability space.}
Randomness consists of the initialization $X_0$ and the i.i.d.\ uniform choices of flip positions of the local search. Given the history, the scheduler is deterministic (the rotation pointer of fair tie-breaking is part of the state). Time is the evaluation counter $t=1,2,\dots$ (each $f$-evaluation is one step; the evaluation of the initial solution is $t=1$); a \emph{round} is a batch of $b$ consecutive evaluations of one block; $\{\mathcal F_t\}$ is the natural filtration. We write $\OM_i$ for the main text's $v_i=\OM(x_{B_i})$.

\paragraph{Runtime.}
$T_{\mathcal A}=\min\{t\ge1:\ y_t=x^*\}$ where $y_t$ is the $t$-th evaluated solution and $x^*$ the unique global optimum (first hit; by elitism the optimum is retained). Expected runtime averages over all randomness; \whp{} lower bounds convert to expectation via $\mathbb E[T]\ge t_0\Pr[T>t_0]$.

\paragraph{Stopping times (block $i\ge2$).}
\emph{Grab} $\tau_{\mathrm{grab}}(i)=\min\{t: x_{c_i}(t)=1\}$ (possible only while $\OM_i\le\tfrac{3\ell}{4}$, Lemma~\ref{lem:L1}).
\emph{Lock} $\tau_{\mathrm{lock}}(i)=\min\{t: x_{c_i}(t)=1\wedge\OM_i(t)\le\tfrac{5\ell}{8}\}$; the locked state persists until
\emph{unlock} $\tau_{\mathrm{unlock}}(i)=\min\{t>\tau_{\mathrm{lock}}(i):\OM_i(t)\ge \Dl\}$, which is a necessary precursor of $c_i$ returning to $0$.
\emph{Defense} $\tau_{\mathrm{def}}(i)=\min\{t:\OM_i(t)\ge \Dl\wedge x_{c_i}(t)=0\}$; after $\tau_{\mathrm{def}}(i)$, $c_i\equiv0$ and $\OM_i$ is non-decreasing (monotonicity, Lemma~\ref{lem:L1}).
\emph{Restart time} $T^R=(E-1)R+T^{(E)}$ where $E$ is the first successful epoch; epochs are i.i.d., so $\mathbb E[T^R]\le R/p$ for single-epoch success probability $p$.
The experimental diagnostic \emph{final-lock} ($x_{c_i}=1$ at budget exhaustion) is a reporting quantity only, never a proof object.
Block~1's set of improving positions at time $t$ is $Z(t)$, with $z^*=\lceil2|S_1|\ln n/b\rceil$ the threshold at which the greedy starvation phase ends and $s_n=6\ln n/b$ the per-gate survival bound derived from it.

\paragraph{Key fact used throughout.}
$x^*$ requires all $c_i=0$. Hence any run with $T>\tau_{\mathrm{lock}}(i)$ must pass through $\tau_{\mathrm{unlock}}(i)$ before it can end.

\subsection{Parameter Ledger and Compatibility}
\label{app:params}

\begin{center}
\footnotesize
\begin{tabular}{@{}l@{\ \ }>{\raggedright\arraybackslash}p{0.44\columnwidth}@{\ \ }>{\raggedright\arraybackslash}p{0.30\columnwidth}@{}}
\toprule
 & Condition & Serves \\
\midrule
(P1) & $4\mid\ell$, $k\ge3$, \mbox{$(k-1)(\ell+1)\le n/2$} & construction; \mbox{$|S_1|\in[n/2,n]$} \\
(P2) & $\ell\ge2048\ln n$ & concentration: \mbox{$\sqrt{2\ell\ln n}\le\ell/32$} \\
(P3) & $32b\le\ell$ & L2(iii), L5(d), E1 \\
(P4) & $b\ge\ln^2 n$ & union/Chernoff rates in L5/L6 \\
(P5) & $32kb\le\ell$, \mbox{$\lambda\ge\lambda^*=4kbW/\ell$} & $\delta(\lambda)\le\ell/2$ \\
(P6) & $\kappa\in[\kappa^*,\tfrac14]$, \mbox{$\kappa^*=5k^2\ell\ln n/L$} & racing union (L8) \\
(P7) & (E1 only) \mbox{$\kappa\le(k-1)/48$} & grab window before defense \\
\bottomrule
\end{tabular}
\end{center}

\paragraph{Representative scaling and exponent margins.}
$k=\lceil n^{1/10}\rceil$, $b=\lceil n^{1/5}\rceil$, $\ell=4\lceil n^{2/5}/4\rceil$, $L=n-(k-1)(\ell+1)$, $\kappa=n^{-1/5}$, $\lambda=\lambda^*$. Every condition reduces to an inequality between exponents with strictly positive margin: (P1) $\tfrac1{10}+\tfrac25<1$ (margin $+\tfrac12$); (P2) $+\tfrac25$; (P3) $\tfrac15<\tfrac25$ ($+\tfrac15$); (P4) $+\tfrac15$; (P5) $\tfrac1{10}+\tfrac15<\tfrac25$ ($+\tfrac1{10}$, the tightest); (P6) margins $+\tfrac15$ on both sides; (P7) $+\tfrac3{10}$. Hence the family is direction-conflict-free and satisfies all conditions simultaneously for $n\ge n_0$. The feasible upper bound for $k$ is $\ell/(32b)$ from (P5); if only the \whp{} theorems are needed one may push $k=\Theta(n^{1/5})$ with $b=\lceil\ln^2 n\rceil$.

\paragraph{Failure-rate summary (representative scaling).}
Theorem~\ref{thm:share}(1): $O(n^{-1}+ke^{-0.07b}+n^{-1/5}\ln n+k2^{-c_{\mathrm{esc}}\ell})=O(n^{-1/5}\ln n)$.
Theorem~\ref{thm:share}(2): $O(kn^{-1}+k\ell/n+ke^{-c_{\mathrm{def}}\ell})=O(n^{-1/2})$.
Theorem~\ref{thm:share}(3): $O(k^2\ell/(\kappa n)+n^{-1}+ke^{-c_{\mathrm{def}}\ell})=O(n^{-1/5})$.

\paragraph{Validity threshold $n_0$; general $W$.}
The constants above are stated for readability rather than optimized for the threshold $n_0$; the theorems are asymptotic and the finite-scale experiments validate the mechanisms they identify. The theorems hold for any non-integer $W\in(\tfrac{5\ell}{8}+c\ell,\ (1-c)\ell)$ with adjusted constants; the empirical boundary observed in experiments ($r=0.55$: no separation; $r=0.75$: separation, where a ratio label $r$ denotes $W=r\ell+1/2$) is explained by the exponential escape law in the barrier width $W-\tfrac\ell2$ (App.~\ref{app:experiments}).

\subsection{Structural Lemmas (L1--L4)}
\label{app:structure}

\begin{lemma}[L1: acceptance table]\label{lem:L1}
Single-flip $\Delta f$ under global elitist acceptance:
block-1 private bit $0\to1$: $+W$ (accept); $1\to0$: $-W$ (reject);
grab $c_i\,0\to1$: $W-\OM_i$, accepted iff $\OM_i\le\tfrac{3\ell}{4}$ ($W$ non-integer, no ties);
release $c_i\,1\to0$: $\OM_i-W$, accepted iff $\OM_i\ge \Dl=\tfrac{3\ell}{4}+1$;
flip in $B_i$ with $c_i=0$: $\pm1$ (OneMax gradient);
flip in $B_i$ with $c_i=1$: $\Delta f=0$ (flat; accepted), so $\OM_i$ performs the birth--death chain $\Pr(v\to v{+}1)=\tfrac{\ell-v}{\ell}$, $\Pr(v\to v{-}1)=\tfrac{v}{\ell}$, moving only when block $i$ is scheduled.
\emph{Corollaries (monotone defense / frozen lock):} after $\tau_{\mathrm{def}}(i)$, $c_i\equiv0$ and $\OM_i$ is non-decreasing; after $\tau_{\mathrm{lock}}(i)$, the necessary precursor of $c_i$ flipping back is $\OM_i$ touching $\Dl$.
\end{lemma}

The entire analysis is the race between the defense climb and the grab, and who controls its timing.

\begin{lemma}[L2: initial and post-probe concentration]\label{lem:L2}
With probability $\ge1-2kn^{-4}-2e^{-L/50}$:
(i) $|\OM_i(0)-\tfrac\ell2|\le\sqrt{2\ell\ln n}$ for all $i$ (Hoeffding, union over $k$);
(ii) $Z_0=|\{j\in B_1: x_j(0)=0\}|\in[0.4L,0.6L]$;
(iii) with (P2)(P3), after the probe rounds $\OM_i\le\tfrac\ell2+\tfrac{\ell}{32}+\tfrac{\ell}{32}\le\tfrac{5\ell}{8}$ and $\OM_i\ge\tfrac\ell2-\tfrac{\ell}{32}\ge\tfrac{3\ell}{8}$.
\end{lemma}

\begin{lemma}[L3: defense cost $O(|S_i(a)|)$]\label{lem:L3}
If from some time on $c_i=0$ and $\OM_i\ge\tfrac{3\ell}{8}$, then $\tau_{\mathrm{def}}(i)$ arrives within the next $4|S_i(a)|$ evaluations of block $i$, except with probability $\le e^{-c_{\mathrm{def}}\ell}$.
\end{lemma}
\begin{proof}
At most $\tfrac{3\ell}{8}+1\le\tfrac{\ell}{2}$ improvements are needed for $\ell\ge8$. While the gate stays open and before protection, each own evaluation increases $v=\OM_i$ with probability $\tfrac{\ell-v}{|S_i(a)|}\ge\tfrac{\ell}{4|S_i(a)|}$. Couple these improvements to Bernoulli trials with the latter success probability until protection. Failure to reach protection in $4|S_i(a)|$ evaluations implies that the corresponding binomial count, whose mean is $\ell$, is below $\ell/2$. The multiplicative Chernoff bound gives a failure probability of at most $e^{-\ell/8}$.
\end{proof}

\begin{lemma}[L4: exponential escape from a lock]\label{lem:L4}
Suppose $\tau_{\mathrm{lock}}(i)<\infty$. For any subsequent scheduling,
$\Pr[\tau_{\mathrm{unlock}}(i)-\tau_{\mathrm{lock}}(i)\le 2^{c_{\mathrm{esc}}\ell}]\le 2^{-c_{\mathrm{esc}}\ell}$ (in total evaluations), and $\mathbb E[\tau_{\mathrm{unlock}}-\tau_{\mathrm{lock}}]\ge 2^{c_{\mathrm{esc}}'\ell}$.
\end{lemma}
\begin{proof}
By L1's frozen-lock corollary, until unlock $\OM_i$ is the stated birth--death chain. On $[\tfrac{5\ell}{8},\tfrac{3\ell}{4}]$ the drift is $\tfrac{\ell-2v}{\ell}\le-\tfrac14$ with unit steps: the simplified negative-drift theorem of Oliveto and Witt applies (Markov property, interval length $\tfrac{\ell}{8}$, exponentially-decaying step sizes trivially satisfied), giving the \whp{} bound. The expectation bound follows from the explicit occupancy ratios of the birth--death chain, $\prod_v \tfrac{v}{\ell-v}\ge(\tfrac53)^{\ell/16}$. Block-$i$ evaluations are at most total evaluations, so the bound holds in total time; a union over $\le k$ blocks keeps $k2^{-c_{\mathrm{esc}}\ell}=2^{-\Omega(\ell)}$.
Quantitative remark: the chain's log-drift $\ln\tfrac{v}{\ell-v}$ averages $\approx0.55$ over $[\tfrac{\ell}{2},\tfrac{3\ell}{4}]$, the interval spanned by the measured barrier width $W-\tfrac\ell2$; the escape-law experiment measured the slope $0.578$ with $R^2=0.9998$ (App.~\ref{app:experiments}), confirming the drift constant and not merely its sign.
\end{proof}

\subsection{Ownership: Proof of Theorem~\ref{thm:own}}
\label{app:ownership}

\begin{proof}[Proof of Theorem~\ref{thm:own} (self-loops)]
Fix each block's i.i.d.\ proposal stream in advance; the scheduler chooses only the interleaving, so the outcomes of block $i$'s first $m$ own evaluations are a function of its own randomness: events are independent across blocks and \emph{scheduler-independent} (a block cannot be interleaved against itself, which is the essential difference from cross-ownership). Take $m=\lfloor0.09\ell\rfloor$. Within block $i$'s first $m$ own evaluations:
(a) \emph{Defense is deterministically impossible}: each evaluation adds at most $+1$, so $\OM_i\le \OM_i(0)+m\le\tfrac\ell2+\tfrac{\ell}{32}+0.09\ell<0.622\ell<\tfrac{5\ell}{8}<\tfrac{3\ell}{4}$ (on the L2 concentration event). No concentration inequality is needed beyond initialization.
(b) \emph{Self-lock lower bound}: block $i$'s local search proposes each of its $s_i$ positions uniformly, so $\Pr[\text{proposes }c_i\text{ within }m]=1-(1-1/s_i)^m$, which is the $p_i^{\mathrm{self}}$ of Theorem~\ref{thm:own}; when the block owns only its gate, $s_i=\ell+1$ and this is the $c_\ell$ of Corollary~\ref{cor:self-ownership}. At proposal time $\OM_i<\tfrac{3\ell}{4}$ by (a), so $\Delta f=W-\OM_i>0$ is \emph{accepted} as an immediate global improvement: the block closes its own gate for short-term gain, locking at $\le\tfrac{5\ell}{8}$ with margin $\ge\tfrac{\ell}{8}$. For $\ell\ge110$, $c_\ell\ge0.077$; at smaller scales use the exact $c_\ell$, not the asymptotic constant.
(c) Success requires every block to finish all-ones, hence $\ge0.4\ell>m$ own evaluations per block: every successful run traverses each block's first-$m$ race, and the races are independent across blocks, so $\Pr[\text{no self-lock}]\le\prod_{i\in\mathcal I_{\mathrm{self}}(a)}(1-p_i^{\mathrm{self}})$; any self-lock requires an L4 escape, giving the $\Mhard(a)2^{-c_{\mathrm{esc}}\ell}$ term.
\end{proof}

\begin{figure}[t]
\centering
\includegraphics[width=0.9\columnwidth]{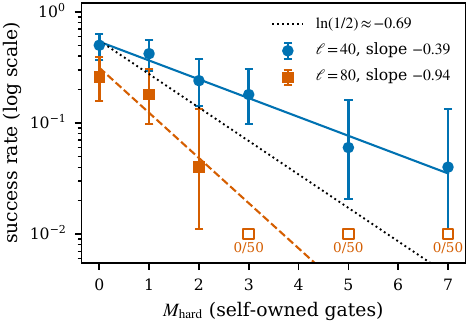}
\caption{Ownership dose--response: \(\ln\Pr(\text{success})\) against the number of self-owned gates \(\Mhard(a)\) at \(\ell=40\) and \(\ell=80\). The decay is geometric (\(R^2=0.908\) at \(\ell{=}40\)), the per-gate footprint of Theorem~\ref{thm:own}, and the slope steepens with \(\ell\) as the finite-scale escape channel closes.}
\label{fig:dose}
\end{figure}

\paragraph{Dose form.}
The self-lock argument applies per self-owned gate independently, giving the geometric dose--response of Fig.~\ref{fig:dose}.

 At finite scale the observed per-gate success multiplier is $1-\plock(1-\pesc)$, where $\plock$ is the measured probability that a self-owned gate is closed within its block's first $m$ own evaluations and $\pesc$ that of escaping the resulting lock within the budget. The multiplier is $0.686$ at $\ell{=}40$ and $0.385$ at $\ell{=}80$: as the escape channel closes with $\ell$ ($\pesc=0.374$ at $\ell{=}40$, $0$ at $\ell{=}80$), the slope steepens toward the asymptotic ``halve per gate.''

\paragraph{Hierarchy and deferred cases.}
Gates owned by the slow-clock large block are rescued by minimum service (Sec.~\ref{sec:share}); acyclic cross-ownership is rescued constructively by sequencing (Theorem~\ref{thm:order}(2)); and only self-loops carry a scheduler-independent early deep-lock bound (Theorem~\ref{thm:own}). The three dimensions are therefore ordered by how much of the repair a scheduler can supply. For cross-owned gates we additionally record
\(\Msoft(a)=\#\{i:a(c_i)=j\neq i,\ s_j\le C_0m_i\}\),
the number of gates whose owner block is small enough to act within the victim's defense horizon $m_i$ ($C_0$ a fixed constant). These are exactly the gates for which a share floor alone leaves the exposure of Theorem~\ref{thm:order}(1), and the quantity reported in the public-campaign divide check (App.~\ref{app:public}).

\subsection{Order: Proof of Theorem~\ref{thm:order}}
\label{app:order}

\paragraph{Assumptions.}
Beyond the machinery of App.~\ref{app:structure}, the order results use two block-level conditions, both instantiated by L2/L3: \emph{(O1) open-gate defense cost}, meaning that with its gate open, block $u$ reaches its defense threshold within $m_u$ own evaluations except with probability $\varepsilon_{d,u}$; and \emph{(O2) completion}, meaning that after all defenses a schedule finds the optimum within a polynomial budget except with probability $\varepsilon_c$ (coupon collector, App.~\ref{app:bal}).

\begin{proof}[Proof of Theorem~\ref{thm:order}(1) (exposure)]
Let $h$ be the number of evaluations block $i$ has received when block $j$'s $q$-th evaluation occurs. Each of block $i$'s own evaluations raises $\OM_i$ by at most one, so $\OM_i<\tfrac{3\ell}{4}$ throughout the window whenever $h$ is below the defense requirement: block $i$ has not defended. Block $j$'s local search proposes each of its $s_j$ positions uniformly, so the probability that none of its first $q$ evaluations proposes $c_i$ is $(1-1/s_j)^{q}$. Once proposed, the closure is accepted because block $i$ is undefended and closing the gate is a strict global improvement. Hence $c_i$ closes with probability at least $1-(1-1/s_j)^q$. In the main setting ($q\ge\lfloor0.15\ell\rfloor$, $s_j=\ell+1$) the right-hand side is about $1-e^{-0.15}\approx0.139$.
Tightening $h$ to $\lfloor3\ell/32\rfloor$ turns the same argument into a deep-lock exposure bound with a smaller constant.
\end{proof}

\begin{proof}[Proof of Theorem~\ref{thm:order}(2) (acyclic sequencing)]
Induct along the topological order of victim$\to$owner edges. When vertex $u$ is served: every gate $u$ owns has its victim earlier in the order, already defended, so those closures are rejected; the owner of $u$'s own gate comes later and has had no service, so $u$'s gate is open. Thus $u$ defends in the open state within $m_u$ own evaluations except w.p.\ $\varepsilon_{d,u}$ (O1). Union over $u$; then defense monotonicity keeps all gates open and (O2) completes. Total budget $\sum_u m_u+G$.
\emph{Implementation note:} the sequencing scheduler is defined from $t=0$ and performs no standard probe rounds (an owner's probe batch could otherwise propose a victim's gate before its defense, breaking the induction). Our implementation conforms ($30/30$ success with zero closures at both $k$); replications that keep probe rounds must schedule them after the defense sequence.
\end{proof}

\subsection{Share I: The Greedy Lower Bound (L5, L6)}
\label{app:greedy}

Let $Z(t)$ be block~1's set of improving positions, $z^*=\lceil 2|S_1|\ln n/b\rceil$, and let $\tau$ be the end of the first round after probing in which block~1's batch has no improvement or $|Z|\le z^*$.

\begin{lemma}[L5: starvation]\label{lem:L5}
With probability $\ge1-n^{-1}-ke^{-0.07b}-e^{-0.49b}-(\text{L2 failure})$: from round $k{+}1$ to $\tau$, greedy selects block~1 every round (strict score dominance, so no ties occur), $\tau$ is triggered by $|Z|\le z^*$ (not by an empty batch), and during this phase each small block has only its probe-round $b$ evaluations, with $\OM_i$ frozen at $\le\tfrac{5\ell}{8}$.
\end{lemma}
\begin{proof}
(a) \emph{Small-block probe estimates $\le\tfrac{3b}{4}$}: per-evaluation acceptance rate $\le\tfrac{9}{16}$ (L2(i) with (P2)), so $\Pr[\mathrm{Bin}(b,\tfrac9{16})\ge\tfrac{3b}{4}]\le e^{-2(3/16)^2 b}\le e^{-0.07b}$; union over $k$. A block whose gate was already grabbed during earlier probes has estimate $0$.
(b) \emph{Block-1 probe batches improve}: $\Pr[\text{no improvement}]\le(1-0.39)^b\le e^{-0.49b}$; every improvement gains at least $\min(W,\ W-\tfrac{5\ell}{8})=\tfrac{\ell}{8}+\tfrac12$.
(c) \emph{Empty batches are rare while $|Z|>z^*$}: probability $\le e^{-bz^*/|S_1|}\le n^{-2}$ per round; at most $Z_0+k\le n$ non-empty rounds; union $\le n^{-1}$.
(d) \emph{Comparison}: $\tfrac{\ell}{8}>\tfrac{3b}{4}$ by (P3).
(e) Unserved small blocks do not move ($\OM_i$ changes only when scheduled).
\end{proof}

\begin{lemma}[L6/L6$'$: lock-in occurs; survival bounds]\label{lem:L6}
Block~1's first-selection order over its positions is a uniform random permutation; improving positions are consumed at first selection (during L5 the grab condition holds throughout). Hence
\[
\begin{gathered}
\Pr[c_i\text{ survives at }\tau]\le\frac{z^*}{0.4L-k}\le\frac{6\ln n}{b}=:s_n,\\
\Pr[\text{all survive}]\le s_n^{\,k-1},
\end{gathered}
\]
and by Markov $\Pr[\#\text{survivors}\ge\tfrac{k-1}{2}]\le 2s_n$. Any grabbed gate is grabbed while $\OM_i\le\tfrac{5\ell}{8}$ (L2(iii)+L5(e)), i.e., grab $=$ lock.
\end{lemma}

\begin{theorem*}[Theorem~\ref{thm:share}(1), restated with constants]
Under (P1)--(P4), with the last-batch estimator (or any estimator of the dominance class noted below), for any tie rule:
$\Pr[T_{\mathrm{greedy}}\le2^{c_{\mathrm{esc}}\ell}]\le O(n^{-1}+ke^{-0.07b}+s_n+k2^{-c_{\mathrm{esc}}\ell})$ and $\mathbb E[T_{\mathrm{greedy}}]\ge(1-o(1))2^{c_{\mathrm{esc}}\ell}$.
\end{theorem*}
\begin{proof}
L5+L6 give \whp{} some $i^\dagger$ with $\tau_{\mathrm{lock}}(i^\dagger)\le\tau<\infty$; by the key fact of App.~\ref{app:notation}, $T>\tau_{\mathrm{unlock}}(i^\dagger)$; L4 finishes. Tie-independence: during L5 dominance is strict; after $\tau$ the schedule is arbitrary (L4 is schedule-independent).
\end{proof}

\paragraph{Note (the estimator class).}
What the proof uses is score dominance: starved blocks score $\le\tfrac{3b}{4}$, while block~1's non-empty batches score $\ge\tfrac{\ell}{8}$. The theorem therefore holds for every estimator in this dominance class: the last-batch gain (the contribution-based standard), any monotone transform of it, windowed averages and EWMA (all block-1 batch gains during the phase are $\ge\tfrac\ell8$, so mixing preserves dominance). The class is also tight: estimators arbitrarily coupled to history are excluded, since a constant-zero estimator makes all scores tie, and fair tie-breaking then reduces to round robin, which succeeds \whp{} (experimentally the two are trajectory-identical in all 30 paired runs, App.~\ref{app:experiments}). Lemma~\ref{lem:antistarv}'s estimator-agnosticism is a separate matter: it is a guarantee for the deficit rule, in the opposite direction.

\subsection{Share II: Round Robin (L7)}
\label{app:fair}

\begin{lemma}[L7: round-robin racing]\label{lem:L7}
Under round robin, by the time block $i$ receives its $4\ell$-th own evaluation, block~1 has had $\le4\ell+2b$ evaluations; the probability block~1 attempted to flip $c_i$ before then is $\le\tfrac{4\ell+2b}{|S_1|}$, and a union over the $k-1$ gates gives $\le\tfrac{10k\ell}{n}$. Combining with L2 and L3: with probability $\ge1-\tfrac{10k\ell}{n}-ke^{-c_{\mathrm{def}}\ell}-(\text{L2 failure})$, every $\tau_{\mathrm{def}}(i)$ precedes any grab attempt, after which $x_C\equiv0$ permanently.
\end{lemma}

\begin{theorem*}[Theorem~\ref{thm:share}(2), restated]
\whp{} (failure $O(n^{-1/2})$ on the representative scaling) $T_{\mathrm{rr}}=\Theta(kL\ln L)$.
\end{theorem*}
\begin{proof}
Upper: after all defenses there is no interference; coupon collector: $2|S_1|\ln n$ block-1 evaluations first-select all positions with probability $\ge1-|S_1|n^{-2}$, small blocks analogously with $2\ell\ln n$; the round robin wall clock is $k\times$ own evaluations.
Lower: $x^*$ requires every initially-zero bit of $B_1$ to be first-selected; the coupon-collector lower bound gives \whp{} $\ge(1-o(1))|S_1|\ln L$ block-1 evaluations, and round robin gives block~1 exactly a $1/k$ share.
\end{proof}

\subsection{Share III: The Deficit Floor (L8, L9) and Theorem~\ref{thm:share}(3)}
\label{app:bal}

\begin{proof}[Proof of Lemma~\ref{lem:antistarv}]
Let $\Phi(t)=\sum_j D_j(t)$ and $\sigma=\sum_j\rho_j\le1$; within this proof $t$ steps over round boundaries (the evaluation clock advances by $b$ per step). Updates: unselected $D_j(t{+}1)\le D_j(t)+\rho_j b$; selected $D_{j^*}(t{+}1)=\max\{0,D_{j^*}(t)+\rho_{j^*}b-b\}$. We show $\Phi(t)\le\bar\Phi:=k(\dmax/\lambda+b)+b$ by induction ($\Phi(0)=0$).
\emph{Case 1} ($D_{j^*}(t)=0$): by the argmax rule, $\lambda D_i\le \est{i}+\lambda D_i\le \est{j^*}\le\dmax$ for every $i$, so $\Phi(t)\le k\dmax/\lambda$; the per-round growth is $\le\sigma b\le b$, hence $\Phi(t{+}1)\le\bar\Phi$.
\emph{Case 2} ($D_{j^*}(t)\ge b$): the selected deficit decreases by $b(1-\rho_{j^*})$ while the others gain $\le\sum_{j\ne j^*}\rho_j b$; net change $\le(\sigma-1)b\le0$.
\emph{Case 3} ($0<D_{j^*}(t)<b$): argmax gives $\lambda D_i\le\dmax+\lambda D_{j^*}<\dmax+\lambda b$ for all $i$, so $\Phi(t)\le k(\dmax/\lambda+b)$ and growth $\le b$.
In all cases $\Phi(t{+}1)\le\bar\Phi$; and $D_i\le\Phi$. On Masked OneMax, $\dmax\le bW$, and (P5) yields $\delta\le\tfrac{\ell}{4}+2kb\le\tfrac{\ell}{2}$.
\end{proof}

\begin{corollary}[Deprivation bound]\label{cor:debt}
Deterministically $D_i(t)\le\delta(\lambda)$ for all $t$; hence every maximal streak of rounds in which block $i$ has positive deficit but is not served lasts at most $\delta(\lambda)/(\rho_i b)+1$ rounds.
\end{corollary}
\begin{proof}
The potential proof gives the deterministic invariant $D_i(t)\le\delta$. During a maximal streak of $m$ unserved rounds with $D_i>0$ throughout, $D_i$ grows by exactly $\rho_i b$ per round, so $(m-1)\rho_i b\le\delta$.
\end{proof}

\paragraph{The reported deprivation statistic.}
The statistic we report is the \emph{debt period} of Corollary~\ref{cor:debt}: the maximal streak of rounds in which a block carries positive deficit without being served. It is the deterministically bounded part of the time between services, the remainder being a block's consumption of previously earned surplus credit ($r_i>\rho_i tb$), which costs nothing. The runtime proofs use only the cumulative floor.

\begin{lemma}[L8: floor racing]\label{lem:L8}
Block $i$ receives its $4\ell$-th own evaluation by wall clock $T_i\le(4\ell+\delta+b)/\rho_s\le\tfrac{5\ell(k-1)}{\kappa}$; hence
$\Pr[\text{any small block is grab-attempted before defending}]\le\tfrac{5\ell(k-1)^2}{\kappa|S_1|}\le\tfrac{10k^2\ell}{\kappa n}$
($=10n^{-1/5}$ on the representative scaling).
\end{lemma}

\begin{lemma}[L9: completion accounting]\label{lem:L9}
$\rho_1=\tfrac12$ gives $r_1(t)\ge\tfrac{t}{2}-\delta$ ($t$ the evaluation clock), so block~1's $2|S_1|\ln n$ own evaluations arrive within wall clock $4|S_1|\ln n+2\delta$; each small block completes ($2\ell\ln n$ own evaluations) within wall clock $\le 3k\ell\ln n/\kappa\le\tfrac{3L}{5k}$ by (P6). Hence $T_{\mathrm{floor}}\le4|S_1|\ln n\,(1+o(1))$ except with probability $O(n^{-1})$.
\end{lemma}

\begin{proposition}[U: universal lower bound]\label{prop:U}
For every scheduler, \whp{} $T\ge(1-o(1))|S_1|\ln L$ (block-1 coupon collector; scheduling-independent).
\end{proposition}

Theorem~\ref{thm:share}(3) combines L8, L9, and Proposition~U; the failure rate is dominated by L8's $O(k^2\ell/(\kappa n))$. The leader's $\rho_1=\tfrac12$ is an efficiency floor from the completion argument (L9), not a fairness quota; Lemma~\ref{lem:antistarv} itself holds for any $\rho$ with $\sum_i\rho_i\le1$.

\subsection{Expected Runtime and Restarts (E1, L10)}
\label{app:expected}

\begin{proposition}[E1: plain variants are exponential in expectation]\label{prop:E1}
Under (P1)--(P7), plain round robin and the plain deficit rule satisfy $\mathbb E[T]=2^{\Omega(\ell)}$.
\end{proposition}
\begin{proof}
(\emph{deficit rule}) By the $\rho_1$ floor, block~1's first $\ell$ own evaluations occur within wall clock $\le2\ell+2\delta\le3\ell$. During this window a small block's budget is $\le\rho_s\cdot3\ell+b$ (score pinning: early $\est{1}\ge\tfrac{\ell}{8}>b\ge\est{i}$, so small blocks are selected only via deficit, giving $r_i\le\rho_s tb+b$). Hence $\OM_i\le\tfrac{5\ell}{8}+\tfrac{3\kappa\ell}{k-1}+b\le\tfrac{5\ell}{8}+\tfrac{3\ell}{32}<\tfrac{3\ell}{4}$ by (P3)(P7): the grab window is open. With probability $\ge\tfrac{\ell}{2|S_1|}$, one of block~1's first $\ell$ own evaluations selects some $c_i$. At the grab, the margin to the defense line is $\Dl-\OM_i\ge\tfrac{\ell}{8}-\tfrac{3\ell}{32}=\tfrac{\ell}{32}$. (This is not literally the $\tau_{\mathrm{lock}}$ of App.~\ref{app:notation}, whose definition requires $\OM_i\le\tfrac{5\ell}{8}$; but L4 holds for any $\Omega(\ell)$ margin with the drift interval $[\OM_{\text{grab}},\tfrac{3\ell}{4}]$ and an adjusted constant, so the exponential conclusion is unchanged.) Then $\mathbb E[T]\ge\tfrac{\ell}{2|S_1|}(1-o(1))2^{c''\ell}=2^{\Omega(\ell)}$.

(\emph{round robin}) Take the window to be small block $i$'s first $\lfloor\ell/8\rfloor$ own evaluations: within it, deterministically $\OM_i\le\tfrac{\ell}{2}+\tfrac{\ell}{32}+\tfrac{\ell}{8}$ (each evaluation adds at most $1$), leaving margin $\ge\tfrac{3\ell}{32}$. (The window must be short: by L3 the block has defended \whp{} within $4\ell$ own evaluations, and a grab that late need not be a deep lock.) Under round robin this window spans wall clock $\approx k\ell/8$, during which block~1 has $\approx\ell/8$ evaluations, so $\Pr[\text{grab within the window}]\ge\tfrac{\ell}{16|S_1|}$, and the same argument gives $2^{\Omega(\ell)}$.
\end{proof}

\paragraph{Linkage.}
E1 shows the \whp{} upper bounds of Theorem~\ref{thm:share}(2)/(3) cannot be upgraded to expectation directly: the expectation story must go through restarts. (P7) is needed only by E1; the experimental main setting ($\kappa=0.25$, $k=4$) sits outside it, consistent with the measured non-certain lock rate of $12\%$.

\begin{lemma}[L10: greedy single-epoch success]\label{lem:L10}
For epoch budget $R\le2^{c_{\mathrm{esc}}\ell/2}$, writing $\varepsilon_{\mathrm{L2}}$ for the failure probability of Lemma~\ref{lem:L2},
\[
\begin{aligned}
&\Pr[\text{greedy epoch succeeds}]\\
&\quad\le(n{+}1)\max\bigl(e^{-0.19b},\,2^{-0.97(k-1)}\bigr)\\
&\quad\phantom{\le{}}+R\,2^{-c_{\mathrm{esc}}\ell}+\varepsilon_{\mathrm{L2}}
\;=\;2^{-\Omega(\min(b,k))}.
\end{aligned}
\]
\end{lemma}
\begin{proof}
Success requires no gate to be grabbed while its block is undefended. After probing and before greedy first leaves block~1 nobody defends (L5), so success requires all gates unconsumed at the departure round. Per round: at improving-position level $z\ge0.2L$, an empty batch (the only way to depart) has probability $\le e^{-0.19b}$; at $z<0.2L$, all $k-1$ gates surviving has probability $\le(z/(0.4L-k))^{k-1}\le2^{-0.97(k-1)}$ (L6$'$); the $z^*$-trigger case is covered by the latter. Sum over $\le n{+}1$ rounds. A post-departure grab of an undefended block is a lock, requiring an in-epoch escape: the $R\,2^{-c_{\mathrm{esc}}\ell}$ term.
\end{proof}

\begin{corollary}[Restart separation]\label{cor:restart}
With restart periods $R_{\mathrm{floor}}=8|S_1|\ln n$ and $R_{\mathrm{rr}}=8k|S_1|\ln n$, the expected runtimes obey
$\mathbb E[T^R_{\mathrm{floor}}]=O(n\ln n)$ and
$\mathbb E[T^R_{\mathrm{rr}}]=O(k\,n\ln n)$.
For greedy, for every restart period $R\ge1$,
$\mathbb E[T^R_{\mathrm{greedy}}]\ge 2^{\Omega(\min(b,k))}=2^{\Omega(n^{1/10})}$ on the representative scaling.
\end{corollary}
\begin{proof}
(1) With $R_{\mathrm{floor}}=8|S_1|\ln n$ (resp.\ $R_{\mathrm{rr}}=8k|S_1|\ln n$), a single epoch succeeds with probability $1-O(n^{-1/5})$ by Theorem~\ref{thm:share}(3) (resp.\ (2)), so $\mathbb E[T^R]\le R/p=O(n\ln n)$ (resp.\ $O(kn\ln n)$).
(2) For greedy and any $R\le2^{c_{\mathrm{esc}}\ell/2}$, L10 gives $\mathbb E[T^R]\ge R/q\ge2^{\Omega(\min(b,k))}$; for $R>2^{c_{\mathrm{esc}}\ell/2}$ the first epoch \whp{} locks and does not escape within $2^{c_{\mathrm{esc}}\ell/2}$ evaluations, so $\mathbb E[T^R]\ge(1-o(1))2^{c_{\mathrm{esc}}\ell/2}$. On the representative scaling both branches are $2^{\Omega(n^{1/10})}$.
No circularity: (1) uses only the \whp{} theorems plus epoch independence; (2) uses only L10 and L4.
\end{proof}

\subsection{Steady State of the Deficit Rule}
\label{app:alpha}

Write $s_i(t)=r_i(t)/t$ for empirical shares at round boundaries. Assumption (A1): $\est{i}(t)\in[0,\dmax]$, arbitrary; (A2), for steady-state statements only: constant $\est{i}\equiv\Delta_i$ with a unique leader $i^*$ and gaps $\mathrm{gap}_i=\Delta_{i^*}-\Delta_i>0$.

\begin{proposition}[Steady state]
\label{prop:steady}
Under (A1)+(A2), $s_i(t)\to s^\infty_i$ where $s^\infty_i=\rho_i$ for $i\ne i^*$ and $s^\infty_{i^*}=1-\sum_{j\ne i^*}\rho_j$, with $|s_i(t)-s^\infty_i|\le\tfrac{\delta+b}{t}$ for $i\ne i^*$ and $|s_{i^*}(t)-s^\infty_{i^*}|\le\tfrac{(k-1)(\delta+b)}{t}$. Moreover $s^\infty$ is the unique optimum of the floor-constrained utilitarian LP $\max\{\sum_i\Delta_i s_i:\ s\in\Delta_k,\ s_i\ge\rho_i\}$.
\end{proposition}
\begin{proof}
Lower bounds are Lemma~\ref{lem:antistarv}. Upper bounds ($i\ne i^*$): if $i$ is selected at round $t$ then $\Delta_i+\lambda D_i\ge\Delta_{i^*}$, so $D_i\ge\mathrm{gap}_i/\lambda>0$, i.e.\ $r_i<\rho_i t$; hence after each selection $r_i\le\rho_i t+b$, and $s_i\to\rho_i$. The leader takes the residual; its deviation is the sum of the others' (the $k-1$ factor). The LP's optimum is ``everyone at the floor, residual to the leader,'' which matches $s^\infty$ coordinate-wise; uniqueness follows from the unique leader.
\end{proof}

\paragraph{Where the quotas come from.}
Blocks have demands $w_i>0$ (here the block's coupon cost $|S_i|\log|S_i|$; in other settings difficulty or coupling cost), and the quotas are demand-proportional at the reserved scale, $\rho_i=\kappa\,w_i/\sum_j w_j$.

\paragraph{Numerical validation.}
Instantiated at the experimental parameters ($k{=}4,\ell{=}40,L{=}5000,\kappa{=}0.25$, cost weights), Proposition~\ref{prop:steady} predicts the measured shares to a mean absolute error of $3.3\times10^{-5}$ over an 18-point grid.

\subsection{The Sequencing Scheduler: Guarantees}
\label{app:goseq}

The victim-first portfolio scheduler of Sec.~\ref{sec:exp-mwis} has three black-box components. \emph{Probe}: a fixed fraction of the budget optimizes each block alone from the initial state on an equal slice, and blocks are ranked by attained solo value $\hat v_u$, ascending. \emph{Serve}: most of the budget serves blocks in that order, each continuously until stagnation. \emph{Gate}: the remainder runs a contribution-greedy \emph{shadow} from the same initial state; the served track is output only if it beats the shadow by a fixed margin, otherwise the shadow is output. Constants are in App.~\ref{app:goseqconfig}.

\begin{proposition}[Victim-first portfolio: recovery, safety, fulfillment]
\label{prop:goseq}
\emph{(i) Order recovery.} Suppose the victim$\to$owner structure is layered and the probe length $m_1$ satisfies the \emph{separation condition}: every victim block saturates its solo ceiling within $m_1$ evaluations while every owner's solo value at $m_1$ exceeds every victim ceiling. Then with probability at least $1-2k\varepsilon_1$, where $\varepsilon_1$ bounds a single block's probe failure, the ascending $\hat v$ order places all victims before all owners. It is then a topological order of $H(a)$, and the serve phase realizes Theorem~\ref{thm:order}(2).
\emph{(ii) Unconditional safety.} For every instance and every random seed, the scheduler's output is at least the shadow's final value.
\emph{(iii) Conditional fulfillment.} Under the separation condition and the premises of Theorem~\ref{thm:order}(2), the served track attains the sequencing guarantee, and on the construction the acceptance gate selects it.
\end{proposition}

\begin{proof}[Proof of Proposition~\ref{prop:goseq}(i)]
By the separation condition, within $m_1$ evaluations each victim's solo value saturates at its ceiling $V_i$ except w.p.\ $\varepsilon_1$ (a coupon/climb bound identical to (O1)), and each owner's solo value exceeds $\max_i V_i$ except w.p.\ $\varepsilon_1$ (constant density of improving moves in the owner's larger block). A union bound over the $\le 2k$ events yields $\hat v_{\text{victim}}<\hat v_{\text{owner}}$ pairwise, so ascending $\hat v$ places all victims before all owners; in a layered victim$\to$owner graph any such order is topological. The serve phase then realizes the schedule of Theorem~\ref{thm:order}(2), with serve-to-stagnation standing in for the defense-threshold stopping rule; on the construction the stagnation rule terminates each victim's phase only after its defense completes (the climb has no plateau below the threshold), preserving the induction.
\end{proof}

\begin{proof}[Proof of Proposition~\ref{prop:goseq}(ii)--(iii)]
(ii) The output is $\max$ of the served track and the shadow by the gate's definition, hence $\ge$ the shadow pointwise on every seed. (iii) Under Proposition~\ref{prop:goseq}(i) the served track inherits the sequencing guarantee $V^*$; on the construction the shadow, being contribution-greedy on a residual budget, is capped below $V^*/(1+\tau)$ by Theorem~\ref{thm:share}(1)'s mechanism, so the gate selects the served track.
\end{proof}

\paragraph{Reference point of the safety guarantee.}
Never-worse holds against the \emph{budget-matched} shadow, not against a full-budget greedy run; empirically the distinction is small, since full-budget greedy makes its last strict improvement early and the shadow's final value usually equals it exactly (median relative gap $0$). Nor is the shadow idle insurance: the acceptance gate adopts it on a majority of cells, and ablating it costs $2.41\%$ median on those cells, while an adaptive (stagnation-terminated) shadow produces outputs identical to the fixed split on all 186 instances.

\section{Benchmarks and Instances}
\label{app:benchmarks}

Each round's parameter matrix, arms, seeds, and quantitative pass/refute criteria were fixed before it was run; no instance, seed, or cell was added, removed, or chosen after results existed.

\subsection{The Planted MWIS Family}
\label{app:mwisfamily}

The planted family instantiates the expiring-opportunity mechanism in maximum-weight independent set with no engineered penalty term: communities are the CC blocks, and each \emph{gate vertex} is a boundary vertex whose selection yields an immediate gain but excludes a community's larger aggregate value. Feasibility itself is the gate.

\paragraph{Construction.}
Every instance uses $k=8$ communities: one central community and seven peripheral communities. The central community contains 64 unit-weight base vertices; each peripheral community contains $m=12$ mutually compatible unit-weight vertices. For each peripheral community there is one gate vertex of weight $W=4.5$ that conflicts with all 12 of its vertices, so the gate is more attractive than any single vertex but worth less than the community total ($2<W<m$), and every closed gate costs exactly $12-4.5=7.5$, which is what makes the loss accounting of Table~\ref{tab:mwis} exact. Each of the seven groups additionally contributes one central filler vertex and one peripheral shadow vertex, so the realized community sizes are $64+7+7=78$ for the central community (base, gate, and filler vertices) and $12+1=13$ for each peripheral community: $n=169$ vertices and $91$ edges in total, with known optimum $155$.

\paragraph{The five instances.}
The five instances are not independently generated structures. They are five deterministic vertex-relabeling permutations of the same graph (graph seeds $0$--$4$); adjacency, weights, community labels, and the gate--victim relations are permuted consistently, so the instances are strictly isomorphic and $m$ and $W$ never change. The five instances therefore differ only in vertex numbering, never in structure or difficulty; the permutations exist to rule out accidental effects of vertex numbering and processing order. Each instance is run with 10 paired search seeds ($700$--$709$) at a budget of $30{,}000$ evaluations.

\paragraph{Variants.}
A slow-clock variant reduces the owners' service rate so that grabs are rare, isolating the share dimension; a self-owned variant assigns each gate vertex to the community it harms, instantiating $\Mhard>0$. The anytime view of the planted campaign is Fig.~\ref{fig:mwis} in the main text.

\subsection{Public Instance Families}
\label{app:publicinstances}

186 instances from three families. CATS (30): generated with CATS v2.2, five distributions $\times$ six seeds; generator parameters and seeds disclosed. Kidney exchange (79): the first 100 artificially generated kidney-exchange instances of PrefLib, converted to maximum-weight clique instances, less the empty instances and the 20 instances used in earlier pilots. DIMACS-W (77): the 80 unweighted clique graphs of the second DIMACS implementation challenge under the standard weighting $w_i=(i\bmod200)+1$, less three graphs too large for the evaluation budget. Decomposition (Louvain community detection) and the inclusion/exclusion rules above were fixed before any optimization run.

\subsection{The LLM Multi-Agent System}
\label{app:llmsystem}

The optimized system consists of five roles: Planner, Selector, Reasoner, Verifier, and Synthesizer, evaluated end-to-end on HotpotQA distractor questions. Each role's internal workflow is represented as a linear chain in JSON; a node carries six fields (\texttt{phase}, \texttt{type}, \texttt{action}, \texttt{start\_state}, \texttt{end\_state}, \texttt{key}), and adjacent nodes must satisfy state continuity. A node either invokes the execution model or applies a deterministic primitive: conditionals, loops, early exit, JSON parsing, state assignment, length checks, and set union. All arms start from the same \emph{bare-minimal} workflows: Planner and Verifier are initially pass-through nodes; Selector, Reasoner, and Synthesizer each contain one basic model call. All five role workflows are executed by a local Qwen3.5-4B model; DeepSeek-V3.2 serves as the variation operator (candidate mutation, crossover, and repair) and never answers a benchmark question.

\section{Experimental Details and Full Results}
\label{app:details}

This part gives the protocol and full results of each experiment in the order of Sec.~\ref{sec:experiments}: Masked OneMax, the deployed configuration of the victim-first portfolio scheduler, the public MWIS campaign, and the LLM multi-agent system.

\subsection{Masked OneMax: Protocol, Full Results, and Audit Notes}
\label{app:experiments}

\paragraph{Protocol.}
The five rounds comprise $11{,}460$ runs in total. The main setting is $k{=}4$, $\ell{=}40$, $b{=}8$, $W{=}3\ell/4{+}1/2$, $\kappa{=}0.25$, and $L{=}5000$, with at least $30$ paired seeds per cell ($50$ for the dose cells) and Wilson intervals throughout.

\begin{figure}[t]
\centering
\includegraphics[width=0.99\columnwidth]{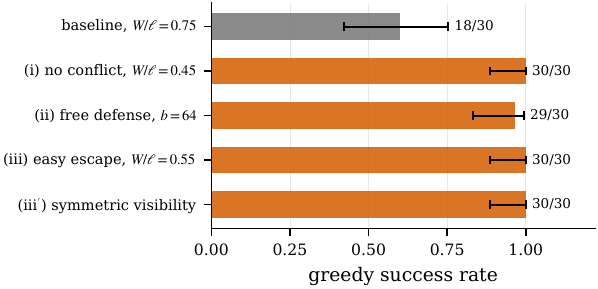}
\caption{Ingredient ablations for the three-ingredient characterization of Table~\ref{tab:ingredients}: greedy's success rate with each ingredient switched off in isolation (Wilson $95\%$ intervals; grey $=$ baseline). Every switch lifts greedy from failure to near-certain success, confirming that all three ingredients (plus visibility asymmetry) are individually necessary for the failure mode. In-panel ratio labels denote \(W=r\ell+1/2\).}
\label{fig:ablation}
\end{figure}

\begin{figure}[t]
\centering
\includegraphics[width=0.99\columnwidth]{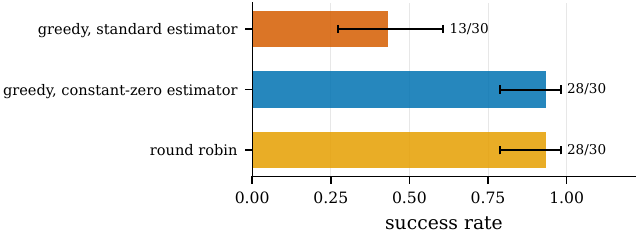}
\caption{The estimator class of Theorem~\ref{thm:share}(1), with Wilson $95\%$ intervals: a constant-zero estimator with fair tie-breaking reproduces round robin trajectory-for-trajectory (identical in all 30 paired runs) and inherits its success rate, while the standard last-batch estimator leaves greedy in the failure regime. The theorem is stated for the dominance class that contains the latter.}
\label{fig:estimator}
\end{figure}

\begin{figure}[t]
\centering
\includegraphics[width=0.99\columnwidth]{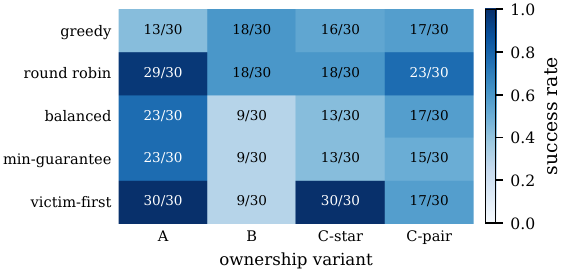}
\caption{Ownership matrix (main setting, $k{=}4$): success rates over schedulers $\times$ decomposition variants. Variant A (gates owned by the slow large block) is rescued by a service floor; variant B (self-loops) resists every scheduler; the star-shaped acyclic variant C-star is rescued by victim-first sequencing, Theorem~\ref{thm:order}(2) ($30/30$ with zero closures).}
\label{fig:matrix}
\end{figure}

Figures~\ref{fig:ablation}--\ref{fig:matrix} present the appendix-level evidence in a uniform style: the ingredient ablations, the estimator-boundary ablation, and the full ownership matrix.

\begin{table}[t]
\centering
\small
\begin{tabular}{@{}p{0.27\columnwidth}p{0.30\columnwidth}p{0.30\columnwidth}@{}}
\toprule
Ingredient switched off & Construction & Result (greedy) \\
\midrule
(i) conflict gate: $W<\ell/2$ & grab rejected from start & success $100\%$ \\
(ii) free defense: $b\gtrsim\ell$ & one probe batch defends & success $96.7\%$ \\
(iii) easy escape: small barrier $W-\ell/2$ & exponential escape law, left end & success rises along the measured law \\
(iii$'$) symmetric visibility & per-bit value $q=W$, gate payoff $qW$ & $56.7\%\to100\%$ \\
\bottomrule
\end{tabular}
\caption{The three-ingredient failure characterization (conflict gate, timely-defense requirement, post-lock invisibility with hard escape); every cell is verified by a dedicated switch-off experiment. All four ablations leave the conflict threshold and defense line invariant except for the ingredient being removed.}
\label{tab:ingredients}
\end{table}

\paragraph{Headline confirmations.}
(1) Orders: round robin and balanced log--log slopes $1.105/1.121$ (criterion $[0.9,1.2]$). Service-share speedups: over the $18$ cells formed by $k{=}3,\ldots,8$ and $\kappa\in\{0.1,0.25,0.4\}$, each cell's speedup is the median of the round-robin runtime divided by the balanced runtime, taken over the seed pairs in which both arms complete; against the predicted $k(1-\kappa)$ the median absolute relative error is $4.6\%$.
(2) Escape law: $\log$ escape rate against barrier width, slope $-0.578$, $R^2=0.9998$; zero escapes at $\ell{=}96$; matches the L4 drift constant $\approx0.55$.
(3) Steady state: predicted-vs-measured share MAE $3.3\times10^{-5}$ over an 18-point grid.
(4) Deficit: $D_i\le\delta$ and the debt-period bound of Corollary~\ref{cor:debt}: zero violations across all runs and all $\kappa$ (deterministic claims, exact check); max debts well inside the bound (e.g., $12/8/6/6/5/4$ batches across the $\kappa$ grid). A deficit is what delivers this floor, and an exploration bonus is not a substitute: longest starvation (batches) is $3$ for round robin, $12$ for a hard minimum guarantee, $31$ for the deficit rule (inside its deterministic bound), and $98$ for a UCB-style policy, which spends its bonus on flat, locked blocks and misses the defense window.
(5) Restarts: with per-strategy periods per Corollary~\ref{cor:restart}, floor $30/30$, round robin $30/30$, strict greedy $0/30$; deep-lock persistence with $\ell=40b$ coupling: $13.3\%\to80\%\to100\%$.
(6) Characterization ablations: $r{=}0.45$: all schedulers $100\%$; $b{=}64$: greedy $96.7\%$ (free defense); visibility switch: greedy $56.7\%\to100\%$, floor $96.7\%\to100\%$ (the switch scales both per-bit and gate payoffs, leaving the conflict threshold, defense line, and escape barrier invariant, and removing only the invisibility ingredient).
(7) Ownership: fixed-window ownership events identical across four schedulers in all $194$ comparable block windows (censoring handled; starved blocks not counted as unlocked); deep-lock rates $0.411$ ($k{=}4$) / $0.486$ ($k{=}8$); the star-shaped acyclic variant with sequencing: $30/30$ at both $k$ with zero closures; dose--response $R^2=0.908$, slope $-0.350$ at $\ell{=}40$.
(8) Estimator ablation: standard/zero/fair success $0.433/0.933/0.933$, zero-estimator and fair trajectory-identical in $30/30$ pairs, one-sided McNemar $p=3.05\times10^{-5}$.

\paragraph{Additional findings.}
(i) Success is flat over $0.1\lambda^*$--$4\lambda^*$: $\lambda^*$ is sufficient, not necessary, and $\kappa$ is the effective finite-scale knob (longest starvation $3356\to238$ evaluations as $\kappa$ rises).
(ii) The probe round is itself one round of forced fairness: any mechanism that delivers $\Theta(\ell)$ timely service before the grabs prevents locks. This is why (P3)(P4) bracket $b$ from both sides, and why trend experiments couple $b$ to $\ell$.

\begin{figure}[t]
\centering
\includegraphics[width=\columnwidth]{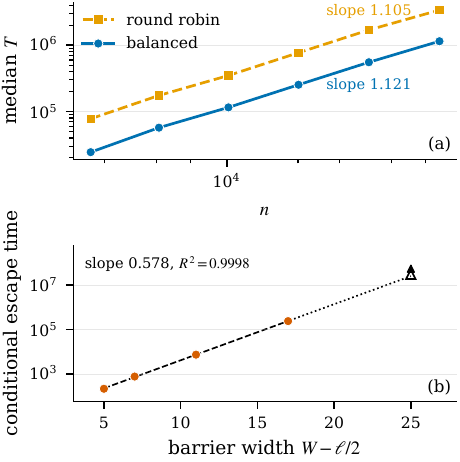}
\caption{Runtime separation on Masked OneMax. (a)~Median runtime in evaluations against problem size (log--log): round robin and the balanced scheduler follow the two predicted polynomial regimes. (b)~Conditional escape time from a deep lock against barrier width (semi-log), the correct finite-scale observable for the exponent (Note R-obs); the dashed line is the fit over the measured widths and the dotted line its extrapolation. The hollow marker is censored at the budget: no escape was observed in \(3\times10^{7}\) evaluations at width \(25\).}
\label{fig:orders}
\end{figure}

\paragraph{Note R-obs (observability of the exponent).}
The starvation phase requires $\ln^2n\le b\le\ell/32$ ((P3)(P4)). This window is empty for $\ell\le24$, so small-barrier families cannot in principle exhibit the exponential order in \emph{total runtime}, and at scales where the window is non-empty ($\ell\gtrsim2000$), the exponential time itself cannot be awaited. The correct finite-scale observable for the exponent is the \emph{conditional escape time} (Fig.~\ref{fig:orders}, right; $R^2=0.9998$), through which Theorem~\ref{thm:share}(1)'s lower bound propagates (L4): observing the escape is observing the mechanism of the bound itself.

\begin{figure}[t]
\centering
\includegraphics[width=\columnwidth]{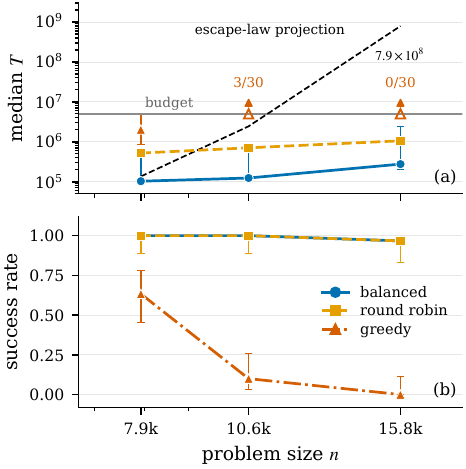}
\caption{Budget-ceiling comparison ($k{=}8$, per-strategy restarts per Corollary~\ref{cor:restart}, batch size coupled to scale as $b=\lceil\ell/5\rceil$, 30 paired seeds per cell). (a)~Median completion time with bootstrap $95\%$ intervals: balanced and round robin complete $29$--$30/30$ at every scale, paired-seed median time ratio $5.99$ against the predicted $k(1-\kappa)=6$; greedy's median is censored at the budget at the two largest scales (hollow markers with arrows, annotated with successes), and the dashed line projects its completion time from the measured escape law. (b)~Completion rate within budget, with Wilson $95\%$ intervals.}
\label{fig:ceiling}
\end{figure}

\paragraph{Note R-ceiling (design of the budget-ceiling experiment).}
The expectation regime is the setting of Corollary~\ref{cor:restart}, so the comparison uses per-strategy restarts, with the batch size coupled to scale as $b=\lceil\ell/5\rceil$, holding $b/\ell$ at the main setting's ratio of $1/5$ at every tier. Its sharpest pre-specified prediction, a trend reversal in greedy's completion, is confirmed (Fig.~\ref{fig:ceiling}): balanced and round robin $30/30$, $30/30$, $29/30$; greedy $19/3/0$, with $22/22$ zero-closure successes and zero lock-escape completions. Seeds are paired, so the pre-specified estimator is the paired-seed median time ratio, which is $5.99$ at all three scales against the predicted $k(1-\kappa)=6$.

\paragraph{Computing environment.}
All theory and MWIS experiments are Python programs parallelized across CPU processes, run on 64-bit Microsoft Windows~11 Pro (10.0.26200) with Python~3.12 on an AMD Ryzen~7 8845HS (8 cores, 16 threads) and 32\,GB of system memory. The public MWIS campaign uses NetworkX~3.3 and SciPy~1.16.3.

\subsection{The Sequencing Scheduler: Deployed Configuration}
\label{app:goseqconfig}

\paragraph{Deployed configuration (frozen).}
Probe phase $=1\%$ of the total budget, split equally across blocks (solo optimization from the initial state); serve phase $=70\%$, blocks in ascending $\hat v$ order, each until $2|S_u|$ consecutive non-improving evaluations; shadow $=$ the remaining $29\%$, contribution-greedy from the same initial state; acceptance threshold $2\%$. All constants, including the probe length required by the separation condition of Proposition~\ref{prop:goseq}(i), were fixed before any public run.

\subsection{Public Campaign: Protocol and Full Statistics}
\label{app:public}

\paragraph{Statistical units.}
All tests average the 10 paired seeds within an instance first and use instances as the unit (Wilcoxon signed-rank on the paired differences, one-sided where pre-specified). The served-track/shadow split is produced by the scheduler's own acceptance gate.

\paragraph{Primary tests (exact values).}
Served-track set ($N=80$): victim-first against contribution-greedy, median $+3.22\%$, $73$ non-zero pairs ($57$ positive, $16$ negative), $W=2137$, one-sided $p=7.7\times10^{-6}$. Victim-first against multi-start greedy, median $+2.92\%$, $77$ non-zero pairs ($60$ positive, $17$ negative), $W=2432$, one-sided $p=1.2\times10^{-6}$. Shadow-selected set ($N=106$): median $+0.25\%$; 56 instances better, 47 exact ties, 3 strictly worse (two by less than $10^{-3}\%$, i.e.\ numerical noise, and one DIMACS-W instance by $1.46\%$). All $186$: median $+1.14\%$. Balanced against greedy on the served-track set: median $+3.59\%$. Shadow ablation (fixed shadow against no shadow, all $186$): median $+0.93\%$ overall, $+2.41\%$ on the shadow-selected set, $143$ non-zero pairs ($109$ positive, $34$ negative). Safety audit: $0$ violations in $5{,}580$ cells. Controlled end-to-end: $50/50$ runs reach the optimum.

\paragraph{Divide check and exposure split.}
For every public decomposition we computed the ownership and exposure counts of Sec.~\ref{sec:ownership} and App.~\ref{app:ownership}: $\Mhard=0$ on $186/186$ (no self-owned critical boundary structure; Louvain assigns nodes to their dense side), natural gate structure in $61$ instances, and small-owner exposure ($\Msoft>0$) in $37$. Because $\Mhard=0$ throughout, the public campaign isolates scheduling, while the planted cells of Sec.~\ref{sec:exp-mwis} show the cost when self-ownership fails. In the post-hoc split by small-owner exposure ($37$ instances with $\Msoft>0$ versus $149$ with $\Msoft=0$), the median gain of victim-first over equal-budget multi-start greedy is $+1.84\%$ on the exposed subset versus $0.00\%$ on the complement ($+1.88\%$ vs.\ $+0.70\%$ over full-budget contribution-greedy); splitting by natural gate structure ($61$ vs.\ $125$) similarly gives $+0.96\%$ versus $0.00\%$ over multi-start ($+1.28\%$ vs.\ $+1.00\%$ over contribution-greedy).

\subsection{LLM Experiment: Implementation and Protocol}
\label{app:llm}

\paragraph{Candidate generation.}
Each optimization step for a role generates three candidates: two direct-mutation candidates and one archive-crossover candidate. Direct mutation conditions on at most three recent failure cases; crossover reads at most eight archived workflows of that role. Every candidate must pass structural validation, state-continuity validation, and a three-question smoke test before entering the development-window evaluation.

\paragraph{Operator qualification.}
Before the formal runs, both operator classes were qualified per role: 15 candidates per class (5 roles $\times$ 3 candidates), with a pre-set $80\%$ pass bar requiring schema validity, state-structure validity, and smoke-test executability simultaneously. Both classes passed $15/15$ (direct mutation with control flow in $10/15$ candidates; crossover in $9/15$). In the formal runs, all five roles use full structural direct mutation and archive crossover.

\paragraph{The balanced scheduler.}
All three arms share the first five probe generations in the fixed order Planner$\to$\allowbreak Selector$\to$\allowbreak Reasoner$\to$\allowbreak Verifier$\to$\allowbreak Synthesizer ($r_i=1$ per role) and differ only in how the remaining 25 generations are allocated, with no LLM calls used for role selection. At generation $t\in\{6,\dots,30\}$, let $r_i$ denote role $i$'s cumulative service count prior to generation $t$. The balanced arm selects the next role deterministically in three steps:
(1)~\emph{Deficit filter}: define $D_i(t)=\max\{0,\,0.1t-r_i\}$; whenever any role has $D_i(t)>0$, eligible roles are restricted to $\{i : D_i(t)>0\}$.
(2)~\emph{Terminal quota}: otherwise, if the number of remaining generations ($31-t$) equals $\sum_{j=1}^5 \max\{0,\,3-r_j\}$, eligible roles are restricted to $\{i : r_i<3\}$, guaranteeing at least $0.1\times 30=3$ services per role. When neither constraint is active, all five roles are eligible.
(3)~\emph{Persistent-contribution score}: among eligible roles, select $\arg\max_i \widehat{V}_i$ with
\[
\widehat{V}_i = \frac{k_i+1}{c_i+1}\,\widehat{m}_i,
\]
where $c_i$ is the cumulative number of evaluated candidates for role $i$, $k_i$ is the number of candidates that strictly improved the development-window score, and $\widehat{m}_i$ is the median cross-window gain retention of role $i$'s accepted edits upon returning to the same rotating window ($0.5$ before any revisit observation is available). Ties in $\widehat{V}_i$ are broken by smaller service count $r_i$ and then by the fixed probe order.

\paragraph{Main hyperparameters.}
\begin{center}
\scriptsize
\setlength{\tabcolsep}{3pt}
\begin{tabular}{@{}ll@{}}
\toprule
Item & Setting \\
\midrule
Dataset & HotpotQA distractor \\
Execution model & Qwen3.5-4B \\
Operator model & DeepSeek-V3.2 \\
Random seeds & $0,1,2$ \\
Total budget & 30 generations \\
Common probe phase & first 5 generations \\
Allocation phase & last 25 generations \\
Allocation arms & contribution-greedy, round robin, balanced \\
Candidates per generation & 3 (2 mutations, 1 crossover) \\
Development pool & 100 questions per seed \\
Rotating window & 20 questions, every 5 gen. \\
Held-out test set & 500 questions \\
Minimum service quota & $\rho_i=0.1$ ($\ge 3$ services) \\
Scheduler tie-breaking & fewer services $r_i \to$ fixed role order \\
Archive cap & 8 workflows per role \\
Acceptance rule & F1 non-worse \\
Acceptance tie-breaking & fewer LLM nodes $\to$ fewer nodes $\to$ incumbent \\
\bottomrule
\end{tabular}
\end{center}

\paragraph{Computing environment.}
Qwen3.5-4B is served locally through an OpenAI-compatible vLLM endpoint on an NVIDIA GeForce RTX~5060~Ti (16\,GB VRAM, CUDA~13.3), with a $32{,}768$-token context and thinking mode disabled. The variation model is reached through a remote OpenAI-compatible API, so its serving hardware is not under our control.

\paragraph{Final testing and reproducibility.}
Only after all arms of a seed complete their 30 generations is the held-out 500-question set read. The final test covers the bare-minimal and post-probe references, the three allocation arms, and a bare-strong reference; reported metrics are answer EM, answer F1, supporting-paragraph recall, error count, timeout count, and inference latency.
All model calls, role selections, candidate-acceptance events, and per-question predictions are logged to disk; model responses are disk-cached, and cached replay is used to check prediction consistency. API keys are never written to experiment configurations or result files.

\end{document}